\documentclass{article} 
\usepackage{iclr2027_conference,times}

\usepackage{amsmath,amsfonts,bm}

\def\eqref#1{equation~\ref{#1}}

\def\1{\bm{1}}

\DeclareMathAlphabet{\mathsfit}{\encodingdefault}{\sfdefault}{m}{sl}
\SetMathAlphabet{\mathsfit}{bold}{\encodingdefault}{\sfdefault}{bx}{n}

\usepackage[T1]{fontenc}
\usepackage[hypertexnames=false]{hyperref}
\usepackage{url}
\usepackage{booktabs}
\usepackage{amsmath,amssymb,amsfonts}
\usepackage{graphicx}
\usepackage{placeins}
\usepackage{float}
\usepackage{flafter}
\usepackage{wrapfig}
\usepackage{xcolor}

\newcommand{\rev}[1]{{#1}}

\newcommand{\dep}{\ell_{\mathrm{dep}}}

\newtheorem{conjecture}{Conjecture}

\title{Models See More Than They Say: The Answer Bottleneck in Multimodal Language Models}

\author{Hong-Han Wang\textsuperscript{*}, Yuntao Wang\textsuperscript{*}, Jiawei Huang \& Hu Ding\textsuperscript{\dag}\\[2pt]
{\normalfont State Key Laboratory of Cognitive Intelligence}\\
{\normalfont University of Science and Technology of China}\\
{\normalfont\small\ttfamily \{hh9999,wangyuntao,hjw0330\}@mail.ustc.edu.cn, huding@ustc.edu.cn}}
\iclrfinalcopy
\begin{document}

\maketitle
{\renewcommand{\thefootnote}{}\footnotetext{\textsuperscript{*}Equal contribution.\quad \textsuperscript{\dag}Corresponding author.}}
\lhead{Preprint}

\begin{abstract}
Multimodal language models can encode useful visual information and still
answer incorrectly. We investigate this gap through the \emph{Guided
Answer Space (GAS)}, an explicit set of candidate answers specifying the
alternatives the model must distinguish. By varying this space while
keeping the image, question, and target answer fixed, and intervening on intermediate
representations, we provide evidence for an \emph{Answer Bottleneck} in
determining correct answers from encoded visual evidence. Crucially,
intermediate visual representations already provide substantial support
for accurate open-ended answers: they help recover accuracy lost to image
corruption and retain much of their contribution even when their states
are held fixed in later layers. Across eleven models on TextVQA and GQA,
two-choice selection depends on visual tokens through fewer layers than
open-ended answering, with a median difference equivalent to 42\% of model
depth; expanding the GAS extends this dependence to later layers. Building
on these findings, we develop a two-stage inference procedure that
constructs a GAS from other models' answers and then selects the final answer from it,
without ground-truth access during either stage. \rev{With only one answer
from each of two other models, this procedure corrects a third of the target
model's original open-ended errors and improves accuracy by 2.49 percentage
points, whereas sampling more answers from the target model itself brings
no gain.} Our findings show that answer requirements shape the decoder's reliance
on visual evidence and that \rev{models can recognize correct answers they
fail to generate}.
\end{abstract}


\vspace{-10pt}
\section{Introduction}
\label{sec:intro}
\vspace{-5pt}

Multimodal language models combine visual encoders with language models to
perform a range of visual tasks through natural language, including scene
understanding, text recognition, and document understanding
\citep{li2025llavaonevision,bai2025qwen25vl}. Advances in visual encoding
and multimodal training have improved their ability to extract information
from images. However, accurate answering also requires the decoder to
relate that information to the question and generate the correct response.
Understanding how visual representations contribute to model predictions
is therefore central to improving multimodal capabilities: it informs
which components to improve during training, how to elicit accurate
responses at inference time, and what visual capabilities benchmark scores
actually measure \citep{liu2024mmbench,chen2024mmstar}.

\begin{figure}[!htbp]
  \centering
  \includegraphics[width=0.90\textwidth]{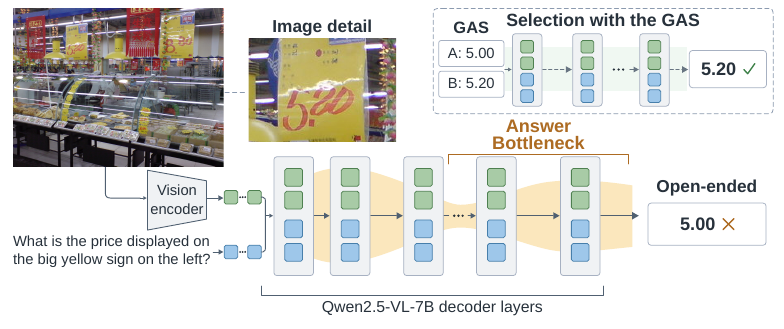}
  \vspace{-6pt}
  \caption{\textbf{The Answer Bottleneck.}
The later decoder layers under the amber bracket illustrate difficulty in determining
a correct answer from encoded visual evidence. On the same TextVQA image
and question, Qwen2.5-VL-7B gives ``5.00'' in open-ended answering and
selects ``5.20'' from the GAS containing its original answer and the reference
answer (inset). Responses are recorded;
the decoder is schematic.}
  \label{fig:overview}
  \vspace{-5pt}
\end{figure}

Yet recent studies reveal a gap between visual representations and final
answers: readouts from a model's visual representations can identify the
correct answer on perceptual tasks even when the model itself answers
incorrectly \citep{fu2025hidden,liu2025visualrepresentations}.
This discrepancy motivates the \textbf{Answer Bottleneck} hypothesis:
even when useful visual information has been encoded, the decoder may
still fail to use it effectively to determine the correct answer.
Figure~\ref{fig:overview} illustrates the role of answer requirements:
for the same image and question, Qwen2.5-VL-7B produces an incorrect
open-ended answer but selects the correct answer from supplied candidates.
Improving multimodal
answering therefore requires understanding not only what the model represents, but
\textbf{how it uses those representations to determine an answer}. Reliably establishing
the contribution of existing evidence is particularly challenging because
later decoder layers can both refine visual representations and use them
to determine a response \citep{neo2025towards,howmllms2025solve}.

To investigate this limitation, we introduce the \textbf{Guided Answer
Space (GAS)}, an explicit set of candidate answers that specifies the
alternatives the model must distinguish. By varying whether the GAS is
supplied and how many candidates it contains, we change the answer
requirements while keeping the image, question, and target answer fixed.
Prior comparisons of multiple-choice and open-ended evaluation show that
answer requirements affect measured performance
\citep{rosenthal2025flaws,chandak2025answermatching}. However, these
behavioral comparisons leave unresolved whether restricting the answer
space also changes how visual representations contribute to answering.
We therefore ask: \emph{how does the GAS change the decoder's reliance on
visual evidence, and can it help the decoder use that evidence more
effectively to determine the correct answer?}

We measure this reliance by zeroing visual token states from different
decoder layers onward and evaluating answer accuracy. We find
that two-choice selection depends on visual tokens through substantially fewer
layers than open-ended answering, with a median difference equivalent to
\textbf{42\% of model depth} across eleven models on TextVQA and GQA.
Moreover, expanding the GAS extends this dependence to later layers,
showing that its size affects visual dependence even within selection.
Using the original open-ended prompt, we then quantify the contribution of
visual representations at these earlier depths. Crucially, transferring
these states recovers much of the accuracy
lost to image corruption, establishing their causal contribution to
open-ended answering. Remarkably, later layers preserve much of the
visual contribution to open-ended accuracy \textbf{even when the
intermediate visual states are held fixed}. These results support the
Answer Bottleneck hypothesis: accurate answering depends not only on the
evidence encoded in visual representations, but also on how effectively
the decoder uses that evidence.

Motivated by these findings, we develop a \textbf{two-stage inference}
procedure with the GAS: first constructing a candidate set from other models'
answers, then selecting an answer from that set using the image and
question. Without ground-truth access during either stage, this procedure
corrects \rev{33.0\%} of original open-ended errors and improves overall
accuracy by \textbf{\rev{2.49}~percentage points (pp)}. Direct selection exceeds frequency voting by
\rev{2.73}~pp on identical candidate pools, demonstrating the
contribution of the selection stage under a fixed budget for candidate
generation.

\vspace{-10pt}
\section{Background and Hypothesis}
\label{sec:setup}
\vspace{-5pt}

To investigate how the GAS affects the decoder's reliance on
visual representations, we first describe how visual information enters multimodal autoregressive
generation (Section~\ref{sec:mllm-background}), then define visual token
dependence and its layer-wise measurement (Section~\ref{sec:dep-def}).
With this measurement established, we formulate the Answer Bottleneck
hypothesis and two conjectures that guide the subsequent experiments
(Section~\ref{sec:two-sources}).

\vspace{-5pt}
\subsection{Multimodal Autoregressive Generation}
\label{sec:mllm-background}
\vspace{-5pt}

The models in our study follow a widely used design that connects a
vision encoder to a decoder-only language model
\citep{liu2024visual,li2025llavaonevision,bai2025qwen25vl}. Given an image $x$
and a text prompt $u$ containing the question and any supplied GAS, the vision encoder $E_{\mathrm{vis}}$ extracts image
features, and a connector $P$ maps them into the language model's embedding
space:
\begin{equation}
Z_{\mathrm{vis}}(x)=P\!\left(E_{\mathrm{vis}}(x)\right).
\label{eq:visual-tokens}
\end{equation}
The sequence $Z_{\mathrm{vis}}(x)$ forms the visual tokens in the input to
the language model backbone. We refer to the hidden states at these
positions as \emph{visual token representations}. For a response
$y=(y_1,\ldots,y_T)$, the model factorizes the conditional probability as
\begin{equation}
p_\theta\!\left(y\mid x,u\right)
=
\prod_{t=1}^{T}
p_\theta\!\left(y_t\mid Z_{\mathrm{vis}}(x),u,y_{<t}\right),
\label{eq:autoregressive}
\end{equation}
where $y_{<t}=(y_1,\ldots,y_{t-1})$ denotes the previously generated tokens
and $\theta$ denotes the model parameters. We index the $L$ decoder layers
by $\ell$. Here, $t$ indexes generation steps, whereas $\ell$ indexes
layers. At each generation step, text tokens can attend to preceding
visual tokens at every decoder layer, allowing the model to use visual
information throughout response generation.

For a given image and question, we define a Guided Answer Space (GAS) as
a finite set of candidate answers explicitly supplied in the prompt.
In \emph{selection}, the model chooses from this set and returns either
the selected answer text or its option label; in \emph{open-ended
answering}, it generates an answer without supplied candidates.
The candidates may be supplied by the benchmark, constructed for
controlled experiments, or generated by models.

\vspace{-5pt}
\subsection{Measuring Visual Token Dependence}
\vspace{-5pt}
\label{sec:dep-def}

To compare the decoder's reliance on visual representations under different
answer requirements, we measure how answer accuracy changes when visual
token states are set to zero from different starting layers onward. We
refer to this sensitivity as \textbf{visual token dependence}, or
visual dependence for brevity. Let $\mathcal V$ denote the visual token positions and
$h_k[\mathcal V]$ their hidden states at the input to decoder layer $k$,
where $k\in\{0,\ldots,L-1\}$. Starting at layer $\ell$, we zero these
states at every remaining decoder layer:
\begin{equation}
h_k[\mathcal V]\leftarrow 0,\qquad k=\ell,\ldots,L-1.
\label{eq:remove-op}
\end{equation}
Let $A^{\mathrm{clean}}$ denote the baseline accuracy and
$A^{\mathrm{remove}}(\ell)$ the accuracy when zeroing starts at layer $\ell$. We summarize this dependence by the \textbf{visual token dependency
depth}: the earliest tested layer from which visual token states can be
zeroed throughout the remaining layers while keeping the accuracy loss
within a specified tolerance:
\begin{equation}
\ell_{\mathrm{dep}}=
\min\left\{\ell\in\mathcal K\;\middle|\;
A^{\mathrm{clean}}-A^{\mathrm{remove}}(\ell)\leq\varepsilon\right\},
\label{eq:removal-depth}
\end{equation}
where $\mathcal K$ is the set of evaluated starting positions and $\varepsilon$ is the
allowed drop in accuracy. A larger $\ell_{\mathrm{dep}}$ means that accurate
answering depends on visual token representations at later layers. To
compare models with different numbers of layers, we use the normalized
depth $\bar\ell_{\mathrm{dep}}=\ell_{\mathrm{dep}}/L$.
We write $\ell_{\mathrm{sel}}$ and $\ell_{\mathrm{open}}$ for selection and
open-ended dependency depths, respectively.
Appendix~\ref{app:measurement} details the measurement settings and
sensitivity analyses.

\vspace{-5pt}
\subsection{The Answer Bottleneck Hypothesis}
\label{sec:two-sources}
\vspace{-5pt}

Because later decoder layers can both refine visual representations and
use existing evidence to determine an answer, continued visual token
dependence may reflect either process.

\noindent\textbf{Answer Bottleneck Hypothesis.}
\emph{A model's ability to answer accurately can be limited by how
effectively it uses encoded visual evidence to determine the correct
answer, even when intermediate representations already provide useful
evidence. We call this limitation the Answer Bottleneck.}

Supplying the GAS reformulates answering as selection from a specified
set of candidates, allowing us to vary the alternatives the model must
distinguish. If fewer alternatives require less processing of visual
evidence, a smaller GAS should allow visual token states to be zeroed from
earlier layers onward with little loss in accuracy.

\vspace{-5pt}
\begin{conjecture}[Answer Space and Visual Dependence]
\label{conj:answer-space}
For the same image, question, and target answer, supplying a small GAS
should reduce visual token dependency depth relative to open-ended answering;
expanding the GAS should increase this depth.
\end{conjecture}
\vspace{-5pt}

Conjecture~\ref{conj:answer-space} concerns how answer requirements affect
visual dependence. Because the Answer Bottleneck concerns determining
answers from already encoded evidence, evaluating this hypothesis also
requires establishing whether earlier representations computed under the
original open-ended prompt contribute to accurate answers.

\vspace{-5pt}
\begin{conjecture}[Early Visual Support for Open-Ended Answers]
\label{conj:intermediate-evidence}
Under the original open-ended prompt, intermediate visual representations
should already provide substantial support for accurate answers at depths
earlier than the open-ended dependency depth $\ell_{\mathrm{open}}$.
We further expect these representations to preserve much of their
contribution to answer accuracy even when their states are held fixed in
later layers.
\end{conjecture}
\vspace{-5pt}

We next examine how the GAS changes visual dependence
(Conjecture~\ref{conj:answer-space}; Section~\ref{sec:separation}),
then ask how much support for open-ended answering is already present
in intermediate representations (Conjecture~\ref{conj:intermediate-evidence};
Section~\ref{sec:after-sufficiency}). Building on these findings, we study
candidate count and answer diversity as complementary aspects of the answer
space and test whether model-generated candidates can improve answer
accuracy (Section~\ref{sec:section5}).

\vspace{-5pt}
\section{The Guided Answer Space Shapes Visual Dependence}
\label{sec:separation}
\vspace{-10pt}

We first compare visual dependence across benchmarks with different answer
requirements (Section~\ref{sec:native-ordering}). Because their images and
questions also differ, we then test Conjecture~\ref{conj:answer-space}
on the same examples with and without the GAS, isolating
its effect for a fixed visual target (Section~\ref{sec:matched}). Finally, we
compare the effects of changing answer requirements within a task with
differences between tasks (Section~\ref{sec:interface-vs-task}).

\vspace{-10pt}
\paragraph{Experimental scope.}
Unless otherwise stated, experiments use eleven models from five
families: LLaVA-OV-Qwen2 (0.5B, 7B), LLaVA-OV-1.5 (4B, 8B), Qwen2-VL
(2B, 7B), Qwen2.5-VL (3B, 7B), and InternVL3 (1B, 8B, 14B). Model
specifications and decoder depths are reported in Appendix~\ref{app:models}.
\vspace{-5pt}

\subsection{Visual Dependence across Answering Settings}
\label{sec:native-ordering}
\vspace{-5pt}

We begin with eight benchmarks under their original answer requirements:
POPE requires yes/no answers; BLINK-spatial and BLINK-depth use two-choice
selection; MMBench and ScienceQA use multiple-choice selection; GQA requires
short open-ended answers; and TextVQA and DocVQA have a broader range of
possible answers. For each model and benchmark, we vary the layer from
which visual token states are zeroed and record answer accuracy.
Figure~\ref{fig:curves}a shows the resulting curves for LLaVA-OV-1.5-8B;
results for all eleven models appear in Appendix~\ref{app:per-cell}.

For LLaVA-OV-1.5-8B, the normalized dependency depth
$\bar\ell_{\mathrm{dep}}$ (Section~\ref{sec:dep-def}) ranges from $0.42$
to $0.53$ across the five benchmarks requiring yes/no or multiple-choice
responses. By contrast, the open-ended depth $\bar\ell_{\mathrm{open}}$
reaches $0.75$ on GQA and $0.92$ on both TextVQA and DocVQA.
Across these benchmarks, broader answer spaces are associated with deeper
visual dependence, a pattern that also appears across the eleven models
(Appendix~\ref{app:per-cell}).

\begin{figure}[!htbp]
  \vspace{-7pt}
  \centering
  \includegraphics[width=0.9\textwidth]{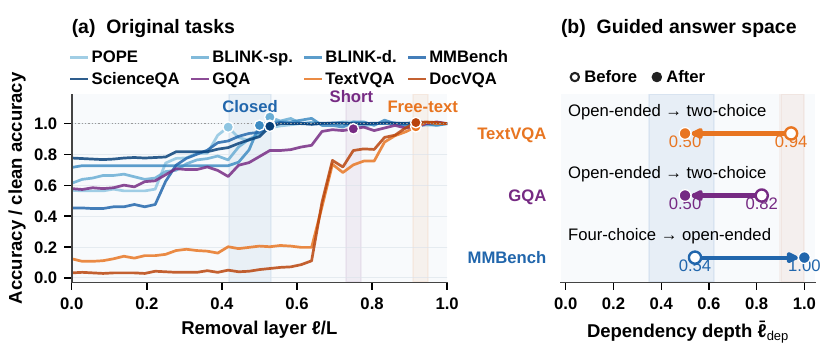}
  \vspace{-15pt}
  \caption{\textbf{The GAS changes visual dependency depth.}
\textbf{(a)} Visual token removal on LLaVA-OV-1.5-8B; markers indicate $\dep$.
\textbf{(b)} Median $\bar\ell_{\mathrm{dep}}$ when adding candidates to
TextVQA/GQA or removing them from MMBench. MMBench compares full-set
selection with open-ended evaluation on initially correct examples.}
  \label{fig:curves}
  \vspace{-10pt}
\end{figure}

\subsection{Supplying the GAS for the Same Visual Target}
\label{sec:matched}
\vspace{-5pt}

To isolate the effect of the GAS from differences in images and questions
across benchmarks, we compare open-ended answering and two-choice
selection on the same 300 examples per task from TextVQA and GQA.
Specifically, we construct the GAS from the correct answer and one
distractor while keeping the image, question, and target answer unchanged.
The two candidates are presented as options A and B in randomized order,
and the model is asked to return the option label. For MMBench, we make
the reverse change by removing the original answer choices and asking
the model to generate the same target answer directly.

Replacing open-ended answering with two-choice selection reduces dependency
depth on both tasks (Figure~\ref{fig:curves}b). Specifically, the median normalized depth
decreases from $0.94$ to $0.50$ on TextVQA and from $0.82$ to $0.50$ on
GQA. Importantly, the same ordering holds for all eleven models on both tasks.
The median difference in normalized depth is
$0.42$, equivalent to approximately fifteen layers in a 36-layer model
(Appendix Table~\ref{tab:interface-shifts}).
Conversely, removing the options from MMBench increases visual dependency depth.
Across the eleven models, the median normalized depth rises from $0.54$
for selection on the full set to $1.00$ for open-ended answering on
examples initially answered correctly in that setting. The same ordering also holds when three models
are evaluated on identical subsets in both settings (Appendix Table~\ref{tab:mmbench-reverse}).

To quantify the image contribution under two-choice selection, we replace
the image with Gaussian noise while leaving the question and candidates
unchanged. This reduces selection accuracy in all eleven models on both
tasks, by 17.7~pp on average (Appendix Table~\ref{tab:ab-image-control}).
\rev{We then repeat the depth comparison on TextVQA questions that
open-ended answering and two-choice selection both answer correctly with
the original image but not with a gray image, so that neither setting can
answer from the text alone. On these questions as well, selection depends
on visual tokens through fewer layers than open-ended answering in all
three models tested (Appendix~\ref{app:image-dependent}).}
We further evaluate semantically harder AutoConverter distractors
\citep{zhang2025autoconverter} on three models and observe the same
ordering between selection and open-ended dependency depths
$\ell_{\mathrm{sel}}$ and $\ell_{\mathrm{open}}$
(Appendix Figure~\ref{fig:app-matched-curves}).
We also examine whether the depth difference observed with the GAS remains
under the original open-ended prompt. To do so, we rank the correct
answer and one distractor by likelihood without listing them in the
prompt. Across three models on both tasks, ranking yields an earlier
dependency depth than free generation, further supporting the link
between answer requirements and visual token dependence
(Appendix~\ref{app:asb-one}).

These controlled comparisons show that supplying the GAS systematically
\textbf{reduces visual token dependency depth} even when the image,
question, and target answer remain unchanged
(Conjecture~\ref{conj:answer-space}).

\vspace{-10pt}
\subsection{Comparing GAS Effects with Task Differences}
\label{sec:interface-vs-task}
\vspace{-5pt}

\begin{wrapfigure}{r}{0.40\textwidth}
\vspace{-15pt}
\centering
\includegraphics[width=\linewidth]{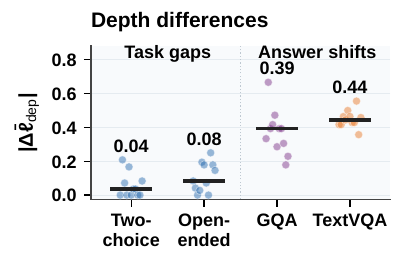}
\vspace{-20pt}
\caption{\textbf{Effects of supplying the GAS exceed the task difference.}
Absolute differences in $\bar\ell_{\mathrm{dep}}$ between TextVQA and GQA
(left) and between open-ended answering and selection within each task
(right). Dots: models; bars: medians.}
\label{fig:symmetric-wrap}
\vspace{-15pt}
\end{wrapfigure}

Having established that supplying the GAS changes visual dependence, we next
assess the magnitude of this effect relative to task differences. TextVQA and GQA differ in both
visual content and answer diversity. We therefore compare their absolute
difference in normalized dependency depth $\bar\ell_{\mathrm{dep}}$ under
the original prompts and
when both tasks use two-choice selection, alongside the changes caused by
supplying the GAS within each task (Figure~\ref{fig:symmetric-wrap}).

The median difference between tasks is $0.08$ under the original prompts
and $0.04$ under two-choice selection. By comparison, supplying the GAS
within a task changes the normalized depth by a median of
$0.44$ on TextVQA and $0.39$ on GQA
(Appendix Table~\ref{tab:symmetric}). These changes are \textbf{approximately five
times} the task difference under the original prompts and \textbf{ten times} the
difference under two-choice selection.

For TextVQA and GQA, the answer space is therefore a
major factor in visual dependence: changing the answer
requirement for a fixed visual target produces larger depth shifts than
the difference between the two tasks.
\phantomsection\label{sec:av-interface}

\vspace{-5pt}
\section{Causal Contributions of Intermediate Visual Representations}
\label{sec:after-sufficiency}
\vspace{-10pt}

\begin{figure}[!t]
  \vspace{-10pt}
  \centering
  \includegraphics[width=0.9\textwidth]{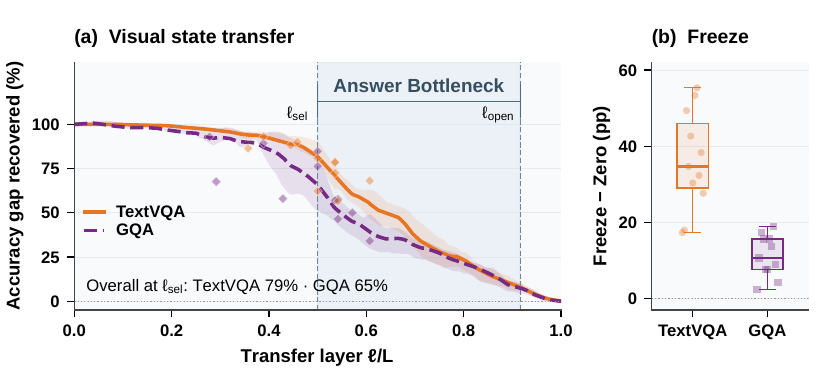}
  \vspace{-20pt}
  \caption{\textbf{Earlier visual representations support open-ended answers.}
\textbf{(a)} Transfer recovery across layers: mean and interquartile range
over eleven models per task, with diamonds at $\ell_{\mathrm{sel}}$.
Shading spans the median $\bar\ell_{\mathrm{sel}}$ to the median $\bar\ell_{\mathrm{open}}$
across both tasks. \textbf{(b)} Freeze $-$ Zero accuracy at
$\ell_{\mathrm{sel}}$. Boxplots show medians and interquartile ranges,
with min--max whiskers.}
  \label{fig:target-to-completion}
  \label{fig:visual-state-transfer-sweep}
  \label{fig:freeze-vs-zero}
  \vspace{-15pt}
\end{figure}

The earlier selection depths $\ell_{\mathrm{sel}}$ raise a central
question: how much support for open-ended answering is already present
at those depths? To test Conjecture~\ref{conj:intermediate-evidence},
we use representations computed under the original open-ended prompt,
first measuring their causal contribution
(Section~\ref{sec:earlier-answer-support}) and then determining
how much of that contribution later layers retain when the visual states
are held fixed (Section~\ref{sec:mediator}).

\vspace{-5pt}
\subsection{Causal Support for Open-Ended Answers}
\label{sec:earlier-answer-support}
\vspace{-5pt}

To establish the causal contribution of intermediate visual
representations, we design a \emph{Transfer} experiment that first
corrupts the image input and then restores the visual states at a chosen
decoder layer. With the original question and open-ended prompt held
fixed, the resulting recovery in accuracy measures how much the restored
representations contribute to answering.

Specifically, we compare three runs on the same examples. \emph{Clean} uses the original
image, whereas \emph{Noise} replaces the image with Gaussian noise.
\emph{Transfer} follows the Noise run up to layer $\ell$, replaces the
visual token representations once with those from the corresponding Clean
run, and then continues the remaining computation and autoregressive
generation. We perform Transfer at the selection dependency depth
$\ell_{\mathrm{sel}}$ measured independently in Section~\ref{sec:matched}.

Let $A^{\mathrm{clean}}$, $A^{\mathrm{noise}}$, and
$A^{\mathrm{transfer}}(\ell)$ denote the open-ended accuracies of these runs
on the same examples. We report the fraction of the accuracy gap between
Clean and Noise recovered by Transfer:
\begin{equation}
R(\ell)=\frac{A^{\mathrm{transfer}}(\ell)-A^{\mathrm{noise}}}
{A^{\mathrm{clean}}-A^{\mathrm{noise}}}.
\label{eq:transfer-recovery}
\end{equation}
Already at the earlier selection depth $\ell_{\mathrm{sel}}$, Transfer
improves open-ended accuracy over Noise for all eleven models on both
tasks. Overall recovery is \textbf{79\% for TextVQA and 65\% for GQA},
computed as the summed Transfer gains divided by the summed Clean--Noise
accuracy gaps across models
(Appendix~\ref{app:visual-state-transfer}).
\rev{Transfer also raises accuracy by 8.28~pp on TextVQA questions that the
Clean run answers incorrectly, with gains in all eleven models
(Appendix~\ref{app:original-errors}), indicating that intermediate visual
representations contain evidence for the correct answer even when the model
answers incorrectly.}
Crucially, representations obtained under the original open-ended prompt
already provide substantial causal support for answering at the
earlier selection depth $\ell_{\mathrm{sel}}$. The layer-wise scan further
shows substantial recovery near $\ell_{\mathrm{sel}}$, followed by a
pronounced decline toward the final decoder layers
(Figure~\ref{fig:target-to-completion}a).

A same-layer control on LLaVA-OV-1.5-8B with TextVQA further reveals a
pronounced difference between visual and text transfer. Specifically,
we repeat Transfer at the text token positions, replacing their states
with the corresponding Clean states from the same layer. Visual transfer
recovers 93.0\% of the Clean--Noise accuracy gap, whereas text transfer
recovers 0.5\%, identifying the visual states as the main source of
recovery in this comparison.

\vspace{-5pt}
\subsection{Continued Access to Intermediate Visual Representations}
\label{sec:mediator}
\vspace{-5pt}

Building on the recovery results, we further quantify how much of this
visual contribution later layers can retain when the intermediate states
are held fixed.
We therefore design
a \emph{Freeze} experiment that separates continued access to visual
evidence from further updates to its representations: at every subsequent
layer, we restore the same visual states from layer $\ell$ while allowing
the text states to continue updating.

For comparison, \emph{Zero} sets the visual states to zero from the same layer
onward, using the operation in Section~\ref{sec:dep-def}. Both conditions
retain the original image and open-ended prompt, so their accuracy
difference measures the support retained in the fixed representations.
We express this gain relative to the Clean--Zero accuracy gap to quantify
how much of the original visual contribution is preserved.

Even with visual states held fixed at $\ell=\ell_{\mathrm{sel}}$, Freeze
achieves higher open-ended accuracy than Zero in all eleven models on
each task, with median gains of 34.7~pp on TextVQA and 10.7~pp on GQA
(Appendix~\ref{app:continued-use}, Table~\ref{tab:app-freeze-zero}). Figure~\ref{fig:freeze-vs-zero}b shows all model-task gains;
the full layer scan appears in Appendix Figure~\ref{fig:app-freeze-depths}.

Freeze recovers a median of \textbf{71\% of the Clean--Zero accuracy gap}
across the 22
model-task combinations. By showing that intermediate visual
representations already contribute to open-ended answers and retain much
of that contribution when held fixed, these experiments provide
causal evidence for Conjecture~\ref{conj:intermediate-evidence}.
The interval $[\ell_{\mathrm{sel}},\ell_{\mathrm{open}})$ places
this early support in relation to the decoder's continued visual dependence.

\vspace{-5pt}
\section{The Guided Answer Space: Analysis and Two-Stage Inference}
\label{sec:section5}
\vspace{-5pt}

The preceding results show that answer requirements shape visual dependence
and that intermediate representations already support open-ended answering.
We now examine how the range of possible answers relates to this dependence
through two complementary analyses: controlled changes in GAS size within
a task (Section~\ref{sec:asb-factors}) and variation in answer diversity
across benchmarks (Section~\ref{sec:corpus}). Building on this analysis,
we develop two-stage inference with model-generated candidates to test
whether the GAS can improve answer accuracy
(Section~\ref{sec:accuracy-ladder}).

\vspace{-5pt}
\subsection{Varying the Size of the GAS}
\label{sec:asb-factors}
\vspace{-5pt}

Whereas Section~\ref{sec:matched} contrasts selection with open-ended
answering, we now vary the size of the GAS while holding the output format
fixed to isolate the effect of candidate count within selection. Starting with two choices, we
increase the candidate set to $N=4$ and 8 on the same TextVQA and GQA
examples, keeping the image, question, and target answer fixed. We use
300 examples per task with LLaVA-OV-1.5-8B, Qwen2.5-VL-7B, and
InternVL3-8B. To distinguish candidate count from the required response,
we repeat each comparison with two output formats, one returning the
option label and the other returning the answer text, holding the
candidates and their order fixed across formats.

\begin{figure}[!h]
  \vspace{-10pt}
  \centering
  \includegraphics[width=0.95\textwidth]{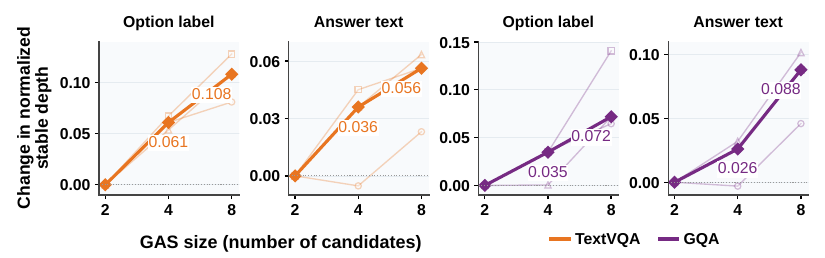}
  \vspace{-10pt}
  \caption{\textbf{Expanding the GAS extends visual dependence to later layers.}
Mean within-example change in stable depth $s_i$ from $N=2$, normalized
by $L$. Thin curves show models; thick curves and labels show their median.}
  \label{fig:depth-factors}
  \vspace{-5pt}
\end{figure}

Because dataset-level accuracy thresholds can obscure changes in
individual examples, we complement the aggregate analysis with each
example's \emph{stable depth} $s_i$, defined as the earliest starting layer such
that removal at that layer or any later evaluated layer yields a correct
answer. For each change in candidate count, we evaluate the same examples
for which this depth is defined under both conditions. Increasing the number of
candidates from two to eight increases the mean depth in all twelve
combinations of model, task, and output format. After normalization by
model depth, the median of these twelve mean increases is $0.077$
(Figure~\ref{fig:depth-factors}). Thus, \textbf{expanding the GAS increases
mean stable depth under both output formats}, linking visual dependence
to the number of answer alternatives the model must distinguish
(Conjecture~\ref{conj:answer-space}).
Moreover, candidate count has a more consistent effect than switching
between the two output formats in this experiment.
Appendix~\ref{app:asb-two} details candidate construction, paired
analyses, and controls for the output format\rev{, prompt length, and
distractor similarity}.

\subsection{Answer Diversity across Benchmarks}
\label{sec:corpus}

\begin{wrapfigure}{R}{0.40\textwidth}
  \vspace{-10pt}
\centering
\includegraphics[width=\linewidth]{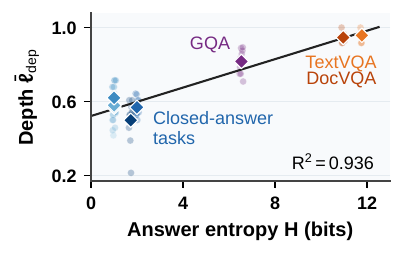}
\vspace{-20pt}
\caption{\textbf{Answer diversity and visual dependence.}
Points show 81 model-task combinations; diamonds show eight task means;
the line fits these means.}
\label{fig:entropy-regime}
\vspace{-15pt}
\end{wrapfigure}

Section~\ref{sec:asb-factors} changes the answer space by varying GAS size
within a task; here we examine the corresponding variation in answer
distributions across the original benchmarks. We quantify \rev{the diversity
of each task's answers} using entropy, $H=-\sum_z p(z)\log_2p(z)$, where
$p(z)$ is the \rev{frequency of answer $z$ among the task's answers: option
labels for benchmarks with fixed answer choices and answer strings for
open-ended benchmarks} (Appendix~\ref{app:validity}).

Across eight task means computed from 81 model-task combinations, more
diverse answer distributions are associated with greater normalized visual
token dependency depths ($R^2=0.936$;
Figure~\ref{fig:entropy-regime}). The yes/no and multiple-choice benchmarks
have lower answer entropy and shallower mean dependency depths, whereas
GQA, TextVQA, and DocVQA have more diverse answers and greater mean
dependency depths. Thus, the effect of GAS size within a task has a corresponding
pattern across the original benchmarks: broader answer spaces
are associated with visual dependence at later layers. Regression and robustness analyses appear in
Appendix~\ref{app:entropy-robustness}.

\vspace{-5pt}
\subsection{Two-Stage Inference with the GAS}
\label{sec:accuracy-ladder}
\vspace{-5pt}

\phantomsection\label{sec:cic}

The effect of the GAS raises a practical question: can guiding the model
with candidate answers improve accuracy? To assess the potential of the GAS
for correcting open-ended errors, we supply the correct answer as one of
two candidates. Selection corrects \rev{90.7\%} of original errors across six
model-task combinations (Appendix~\ref{app:goldfree}).

To realize this opportunity without access to ground-truth answers, we
develop a two-stage inference procedure with the GAS. In \textbf{GAS
construction}, each of the three models in Section~\ref{sec:asb-factors}
serves as the target, while the other two each generate \rev{one greedy answer} to
the same image and question. We deduplicate these \rev{two} answers into a
candidate set. In \textbf{answer selection}, when multiple candidates
remain, we present them as labeled options with the image and question.
We use direct selection, returning the answer whose label has the highest
output logit. For comparison, we apply the same procedure to eight answers
generated by the target itself. Each target is evaluated on 300 TextVQA
and 300 GQA examples.

\begin{figure}[!h]
  \vspace{-5pt}
  \centering
  \includegraphics[width=0.9\textwidth]{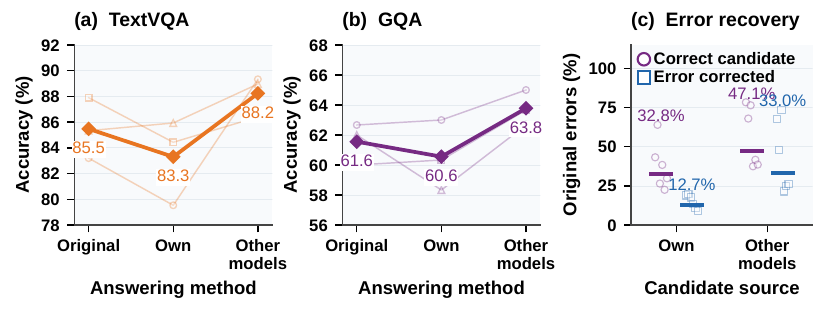}
  \vspace{-15pt}
  \caption{\textbf{Two-stage inference with the GAS improves answer accuracy.}
\textbf{(a,b)} Accuracy with the original prompt or candidates from the
target model (Own) or other models. Thin lines show individual models;
thick lines show overall accuracy. \textbf{(c)} Correct-candidate coverage
and error recovery among original errors, by model and task (points)
and overall (bars).}
  \label{fig:accuracy-ladder}
  \label{fig:goldfree}
  \vspace{-5pt}
\end{figure}

Crucially, with candidates from other models, overall accuracy increases from \rev{73.5\%}
to \rev{76.0\%}, a net gain of \textbf{\rev{2.49}~pp}
(Figure~\ref{fig:goldfree}a,b). On the original open-ended errors, these
candidate pools contain a correct answer in \rev{47.1\%} of cases, and the
procedure corrects \rev{33.0\%} of all original errors. By comparison, candidates
from the target itself yield \rev{32.8\%} coverage and \rev{12.7\%} error recovery
(Figure~\ref{fig:goldfree}c).

To distinguish the contribution of selection from candidate generation,
we compare four methods on identical candidate pools
(Table~\ref{tab:goldfree-readout}). Frequency voting selects the most
frequent answer, while candidate likelihood ranks candidates by mean
per-token log-likelihood under the original open-ended prompt. Both answer
text generation and direct selection receive the GAS: the former
generates the answer text, whereas the latter scores option labels as
described above. Importantly, \rev{the three methods that let the target model
choose all exceed frequency voting; candidate likelihood and direct
selection exceed it by \textbf{3.16} and \textbf{2.73~pp}, respectively. Among the 504}
predictions requiring a choice between \rev{two} distinct candidates,
\rev{the advantage of direct selection} reaches \rev{9.76}~pp. The gains therefore depend on both which
answers are supplied and how the target model selects among them.
Appendix~\ref{app:goldfree} reports full results, uncertainty estimates,
and ablations for candidate selection.

\begin{table}[!htbp]
  \vspace{-10pt}
\centering
\caption{\textbf{\rev{Selection by the target model outperforms frequency voting} on identical candidate pools.}
All methods use identical candidate pools from other models and the same
budget for candidate generation, with 1,800 predictions. Selection costs may
differ. \rev{The two-stage procedure uses direct selection.} Original open-ended accuracy is \rev{73.5\%}.}
\label{tab:goldfree-readout}
\begin{tabular}{lrr}
\toprule
Method & Final accuracy (\%) & Net gain (pp) \\
\midrule
Frequency voting & \rev{73.3} & \rev{$-0.24$} \\
\rev{\emph{Selection by the target model}} & & \\
\quad Candidate likelihood & \rev{\textbf{76.4}} & \rev{\textbf{+2.92}} \\
\quad Answer text generation & \rev{74.8} & \rev{+1.23} \\
\quad Direct selection & \rev{76.0} & \rev{+2.49} \\
\bottomrule
\end{tabular}
\vspace{-10pt}
\end{table}

\vspace{-5pt}
\section{Related Work}
\vspace{-5pt}

\paragraph{Visual representations and information flow.}
Layer-wise analyses trace visual information through multimodal models
\citep{neo2025towards,basu2024understanding,mir2025,vfl2025}, while probes
and internal readouts recover visual content from intermediate states
\citep{jiang2024devils,krojer2026latentlens,liu2025visualrepresentations}.
Related studies examine discrepancies between encoded visual information
and final answers \citep{fu2025hidden,nooralahzadeh2026arbitration}.
\citet{howmllms2025solve} further vary prompts and output formats to study
visual grounding, reasoning, and answer decoding.

\vspace{-5pt}
\paragraph{Efficient computation with visual tokens.}
Visual token pruning reduces inference cost by removing or compressing
tokens \citep{chen2024fastv,lin2024vtw,flowcut2025,hidrop2026,zhang2025vispruner},
with behavior varying across tasks
\citep{wen2025rightproblem,huang2024featherthrottle,wang2026horizon}.
ShortV~\citep{shortv2025} instead freezes visual token updates to reduce
computation. We use freezing to examine whether intermediate visual
representations continue to support open-ended answering without further
updates.

\vspace{-5pt}
\paragraph{Answer spaces and answer selection.}
AutoConverter constructs challenging multiple-choice VQA questions from
open-ended examples \citep{zhang2025autoconverter}, while evaluation
studies examine sensitivity to option labels and prompt formats
\citep{rosenthal2025flaws} and alternatives to multiple-choice scoring
\citep{chandak2025answermatching}. For inference, \citet{fu2023generate}
combine answer generation and selection in VQA. We examine how the GAS
affects visual dependence and evaluate answer selection on identical
candidate pools to separate its contribution from candidate generation.

\vspace{-5pt}
\section{Discussion}
\label{sec:discussion}
\vspace{-5pt}

Our findings support the Answer Bottleneck hypothesis: answer accuracy
depends not only on the information encoded in visual representations,
but also on how effectively the decoder uses it to determine an answer.
Crucially, the GAS changes visual dependence
while the image, question, and target answer remain fixed. Moreover,
\textbf{intermediate visual representations preserve substantial support
for open-ended answering even when their states are held fixed} in later
layers. Their continued contribution therefore motivates improving how
the decoder uses existing evidence, alongside improving the
representations themselves.

Building on this insight, two-stage inference with the GAS improves accuracy
through candidate construction and answer selection. The higher coverage
of candidates from other models creates more opportunities to correct
open-ended errors, while direct selection outperforms frequency
voting on identical candidate pools, establishing the contribution of the
selection stage. Consequently,
improving candidate coverage and the model's ability to distinguish the
available alternatives are complementary directions for more accurate
multimodal answering.

\paragraph{Limitations.}
Our study focuses on decoder-only multimodal models and primarily on short
answers to single-image questions. Extending the analysis to longer
responses, video, and multi-turn interaction would help determine how the
effect of the GAS on visual dependence generalizes to more
complex multimodal tasks.

\subsection*{AI use statement}
We used generative AI tools to assist with experimental code implementation,
synthetic data generation, language polishing, figure editing, and literature search.
The authors reviewed all AI-assisted work and take responsibility for the
final paper.

\subsection*{Ethics statement}
Our work uses publicly available benchmarks and open model checkpoints and
involves no human subjects or private data. We do not foresee direct
negative societal impacts beyond the general risks of improving multimodal
language models.

\subsection*{Reproducibility statement}
All interventions, thresholds, and evaluation settings are specified in
Appendices~\ref{app:measurement}--\ref{app:reproducibility}, with complete
per-model-task results tabulated there. Anonymized code is provided in the
supplementary material.

\FloatBarrier
\bibliography{bibliography/references,references54}
\bibliographystyle{iclr2027_conference}

\clearpage
\appendix
\newsavebox{\apptablebox}
\newenvironment{suppwidth}{\begin{lrbox}{\apptablebox}}{\end{lrbox}%
\ifdim\wd\apptablebox>\linewidth\resizebox{\linewidth}{!}{\usebox{\apptablebox}}%
\else\usebox{\apptablebox}\fi}
\def\answerbottleneckversion{3}
\section*{Appendix overview}

The appendices follow the main argument. First, Appendix~\ref{app:measurement}
establishes the measurement protocol and its sensitivity;
Appendix~\ref{app:fixed-target} details the controlled comparisons with and without the GAS. Appendix~\ref{app:earlier-support} then examines the contribution
of intermediate representations through Transfer, Freeze, and complementary
readouts. Appendix~\ref{app:answer-space} extends the analysis to candidate
count and answer diversity, while Appendix~\ref{app:recovery} evaluates error
recovery and a pruning diagnostic. Finally, Appendix~\ref{app:reproducibility}
summarizes reproducibility and interpretation.

\section{Experimental settings and measurement}
\label{app:measurement}

\subsection{Models, examples, and notation}
\label{app:models}

We evaluate eleven decoder-only multimodal models from five families:
LLaVA-OV-Qwen2, LLaVA-OV-1.5, Qwen2-VL, Qwen2.5-VL, and InternVL3.
Table~\ref{tab:app-models} lists the model names and decoder depths used
throughout the paper. A model-task pair denotes one model evaluated on
one task. Within a comparison of answer requirements, the same examples are used across
answering settings; table captions specify any differences in evaluated
subsets. Across experiments, however, samples from the same benchmark can
differ.

\begin{table}[!htbp]
\centering\normalsize
\caption{\textbf{Models and decoder depths.} $L$ is the number of decoder layers.}
\label{tab:app-models}
\begin{suppwidth}
\begin{tabular}{llr}
\toprule
Model & Family & $L$ \\
\midrule
LLaVA-OV-Qwen2-0.5B & LLaVA-OV-Qwen2 & 24 \\
LLaVA-OV-Qwen2-7B & LLaVA-OV-Qwen2 & 28 \\
LLaVA-OV-1.5-4B & LLaVA-OV-1.5 & 36 \\
LLaVA-OV-1.5-8B & LLaVA-OV-1.5 & 36 \\
Qwen2-VL-2B & Qwen2-VL & 28 \\
Qwen2-VL-7B & Qwen2-VL & 28 \\
Qwen2.5-VL-3B & Qwen2.5-VL & 36 \\
Qwen2.5-VL-7B & Qwen2.5-VL & 28 \\
InternVL3-1B & InternVL3 & 24 \\
InternVL3-8B & InternVL3 & 28 \\
InternVL3-14B & InternVL3 & 48 \\
\bottomrule
\end{tabular}
\end{suppwidth}
\end{table}

The original benchmark evaluation contains 88 model-task pairs across
eight tasks. Sample sizes vary from 124 to 300: 52 pairs use 150 examples,
six use 200, and eight use 300. The eleven BLINK-spatial pairs each use
143 examples, and the eleven BLINK-depth pairs each use 124 examples.
By comparison, the TextVQA and GQA comparisons of answer requirements use 300 examples
per condition, while the larger error recovery evaluation uses 1,000 per pair.
Each table identifies any further restriction, such as selecting examples
answered correctly before intervention.

In open-ended answering, the model generates an answer without supplied
candidates. By contrast, selection provides candidate answers and asks
for either an option label or the answer text. Benchmarks whose original
protocol supplies a fixed candidate set (POPE, BLINK-spatial,
BLINK-depth, MMBench, ScienceQA) are called \emph{fixed-choice} in the
remainder of this appendix. Both settings nevertheless use the same
autoregressive model. Accuracies and recovery rates are proportions
unless a percentage sign is shown; accuracy differences are reported in
percentage points (pp) where indicated.

\paragraph{Answer generation and scoring.}
Option-label selection chooses the option label with the highest logit among the available
options. For comparisons with a supplied candidate set, correctness is determined by the
target candidate's position. For open-ended answers, we instead use greedy decoding, with
a limit of 16 new tokens in the benchmark evaluations and comparisons of answer requirements.
We report binary answer accuracy: after lowercasing and removing surrounding
whitespace, a response is correct if it contains a reference answer as a
substring. The original TextVQA and DocVQA evaluations accept any provided
reference answer; GQA and the controlled GAS experiments use
the target answer for that example. The same rule is applied before and
after intervention. \rev{Two-stage inference (Section~\ref{sec:accuracy-ladder}
and Appendix~\ref{app:goldfree}) and the analyses of individual questions in
Appendices~\ref{app:image-dependent}, \ref{app:original-errors},
and~\ref{app:length-similarity} instead use the benchmark metrics: VQA
accuracy over the ten annotator answers for TextVQA, computed with the MMF
evaluator, and exact match for GQA after lowercasing and removing
surrounding whitespace. Under these metrics, an answer is an error when its
score is zero and correct when its score is positive.}

POPE responses are scored by their initial yes/no answer. Similarly, verification
extracts the first yes/no response and compares it with the proposal's
correctness. The factorial experiment additionally requires answer text
to match a complete candidate; its scoring sensitivity is described in
Appendix~\ref{app:asb-two}.

\subsection{Dependency depth and related measurements}

Decoder-layer inputs are indexed from $0$ to $L-1$, where $L$ is the
number of decoder layers. Removal sets the hidden states at visual token
positions to zero at the input of every layer from $\ell$ onward
(Eq.~(\ref{eq:remove-op})). The visual positions remain in the sequence.
Importantly, information already transferred to text positions can remain
available after removal. The intervention therefore measures dependence on the
visual token states at the affected layers.

The visual token dependency depth $\dep$ is the first evaluated layer
whose accuracy drop is within the tolerance in
Eq.~(\ref{eq:removal-depth}). We use
$\varepsilon=\max(0.02,1.5/n)$, with $n$ equal to the number of examples
included in that measurement. The second term allows for discrete
accuracy changes on small subsets. A bar denotes division by $L$;
$\ell_{\mathrm{sel}}$ and $\ell_{\mathrm{open}}$ specify the answering
setting. Comparisons of normalized depths use the depth of the
corresponding model.

The evaluated positions $\mathcal K$ include the boundary $L$. At
$\ell=L$, the set of layers to zero is empty, so
$A^{\mathrm{remove}}(L)=A^{\mathrm{clean}}$. Thus, a complete scan has
depth $L$ when no earlier position meets the tolerance. The same boundary
convention applies to accuracy-retention thresholds.

To distinguish a first crossing from stable performance at later layers,
we use two additional measurements. A \emph{sustained-crossing depth}
requires the accuracy drop to remain
within tolerance at every later evaluated layer. A
\emph{per-example stable depth} requires an individual answer to remain
correct at all later evaluated layers; its definition and paired analysis
are given in Appendix~\ref{app:asb-two}. The main benchmark comparison
uses the \emph{first-crossing depth}, defined as the earliest evaluated
layer whose accuracy drop is within the tolerance.

To assess the preservation of correct answers separately, some controls
track retention on initially correct examples. If
$\mathcal C$ is the set of examples answered correctly without intervention,
their retained accuracy at layer $k$ is
\begin{equation}
 A_{\mathrm{ret}}(k)=\frac{1}{|\mathcal C|}
 \sum_{i\in\mathcal C}\mathbf{1}[\hat y_i(k)\text{ is correct}].
 \label{eq:app-retention}
\end{equation}
Its threshold is $1-\max(0.02,1.5/|\mathcal C|)$. We identify this subset
explicitly in the verification and Freeze layer scan results. In contrast,
Transfer and Freeze gains at $\ell_{\mathrm{sel}}$ use all 300 examples
and their own experiment's clean baseline.

\subsection{Dependency depths across the original benchmarks}
\label{app:per-cell}

\begin{figure}[!htbp]
\centering
\includegraphics[width=\textwidth]{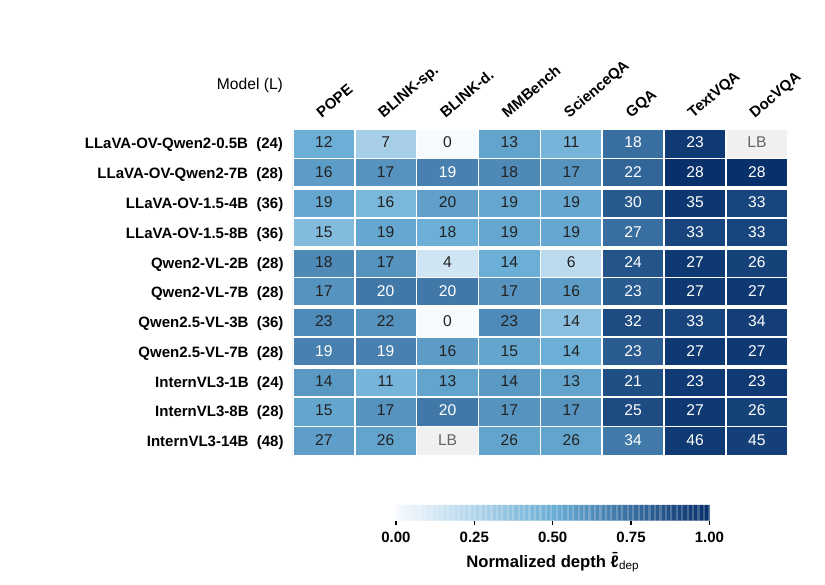}
\caption{\textbf{Visual dependency depth across models and tasks.}
Cells give $\dep$; colors show $\bar\ell_{\mathrm{dep}}$.
``LB'' marks clean accuracy below 0.20. The nominal tolerance is 0.02.}
\label{fig:app-task-depths}\label{tab:per-cell}
\end{figure}

To assess the breadth of the benchmark pattern, Figure~\ref{fig:app-task-depths}
presents all 88 model-task pairs, including the two excluded for clean
accuracy below 0.20. The matrix shows how the separation between fixed
options and open-ended answering varies across models. The entropy analysis uses an additional
accuracy filter specified in Appendix~\ref{app:validity}.

\subsection{Text token removal}

Removing text token states provides a reference for the visual token
intervention. On LLaVA-OV-1.5-8B, we zero the prompt token states after the
image at every layer from the selected starting layer onward. The span
starts immediately after the visual tokens and ends at the last prompt
token. System and chat header tokens before the image are excluded.
Each of the four settings uses 300 examples.

\begin{table}[!htbp]
\centering
\normalsize
\setlength{\tabcolsep}{4pt}
\caption{\textbf{Text token removal on LLaVA-OV-1.5-8B.} Each task uses 300 examples. The uniform reference applies to fixed-choice tasks only; --- indicates that no fixed uniform chance level is defined. No intervention at $L$ reproduces the clean baseline.}
\label{tab:sf1-sanity}
\begin{tabular}{lcccc}
\toprule
Task & clean & zero from $0$ & uniform chance & no intervention ($L$) \\
\midrule
MMBench   & $0.890$ & $0.243$ & $0.25$ & $0.890$ \\
POPE      & $0.887$ & $0.000$ & $0.50$ & $0.887$ \\
GQA       & $0.593$ & $0.003$ & --- & $0.593$ \\
TextVQA   & $0.810$ & $0.027$ & --- & $0.810$ \\
\bottomrule
\end{tabular}
\end{table}

Starting at layer 0 sharply reduces accuracy in all four settings
(Table~\ref{tab:sf1-sanity}). MMBench accuracy is close to the uniform
four-choice baseline, while POPE accuracy falls below the uniform yes/no
baseline. Open-ended GQA and TextVQA have no fixed uniform chance accuracy;
their remaining accuracies are low. The text token dependency depth is
$L$ in all four settings.

\subsection{Sensitivity to the accuracy threshold}
\label{app:threshold-sensitivity}

Because dependency depth is determined by an accuracy threshold, we check
how it changes under nearby tolerances. The nominal values range from
0.005 to 0.03, with the same finite-sample adjustment used above.
Table~\ref{tab:threshold} reports changes in depth relative to the 0.02
setting and the number of depths equal to $L$.

\begin{table}[!htbp]
\centering\normalsize
\caption{\textbf{Sensitivity to the nominal accuracy tolerance.} Depth changes are relative to $\varepsilon_0=0.02$ on 86 model-task pairs. The nominal tolerance is adjusted to $\max(\varepsilon_0,1.5/n)$ for each sample size $n$.}
\label{tab:threshold}
\begin{suppwidth}
\begin{tabular}{rrrr}
\toprule
$\varepsilon_0$ & Pairs & $\dep=L$ & Median $|\Delta\dep|$ \\
\midrule
$0.005$ & $86$ & $7$ & 1 layer \\
$0.01$ & $86$ & $7$ & 1 layer \\
$0.015$ & $86$ & $2$ & 0 layers \\
$0.02$ & $86$ & $2$ & n/a \\
$0.025$ & $86$ & $2$ & 0 layers \\
$0.03$ & $86$ & $2$ & 0 layers \\
\bottomrule
\end{tabular}
\end{suppwidth}
\end{table}

The median absolute change from the 0.02 setting is at most one layer.
However, stricter tolerances increase the number of depths equal to $L$
from two to seven. Thus, the threshold affects individual depth estimates,
while the overall ordering of answering settings remains similar.

\subsection{Sensitivity to the replacement method}
\label{app:replacement-operators}

Zeroing can change the distribution of hidden states. To assess whether
the benchmark pattern depends on this replacement, we also replace visual
states with a mean state from clean examples or with a mean state from a
different image at the same layer. All methods intervene at the same
visual positions and layers.

\begin{figure}[!htbp]
\centering
\includegraphics[width=\textwidth]{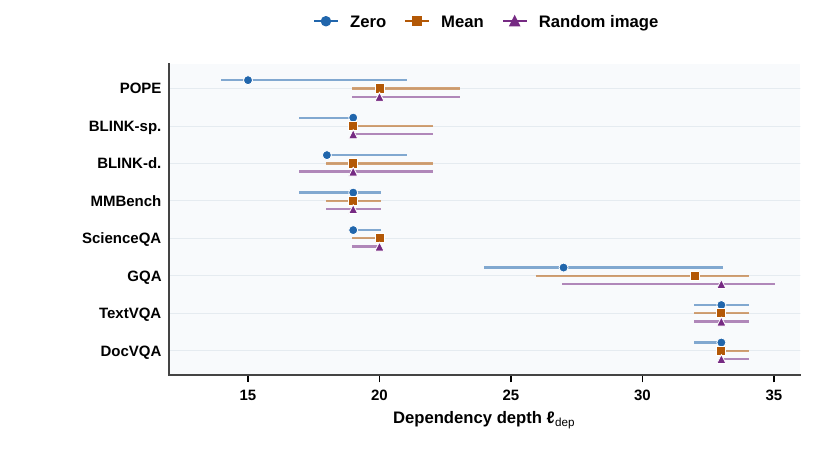}
\caption{\textbf{Dependency depth under different replacement methods.}
Estimates of $\dep$ for LLaVA-OV-1.5-8B with paired 95\% bootstrap
intervals (1,000 resamples). Sample sizes: 143 for BLINK-spatial, 124 for
BLINK-depth, and 300 for the other tasks.}
\label{fig:app-dotrange}
\end{figure}

\begin{table}[!htbp]
\centering
\normalsize
\setlength{\tabcolsep}{4pt}
\caption{\textbf{Replacement method results on LLaVA-OV-1.5-8B.} Entries give layer input depths and paired 95\% bootstrap intervals ($B=1{,}000$). Sample sizes are 143 for BLINK-spatial, 124 for BLINK-depth, and 300 for the other tasks. Accuracies are proportions.}
\label{tab:replacement-operators-appendix}
\begin{suppwidth}
\begin{tabular}{lcccc}
\toprule
Task & baseline acc. & zero $\dep$ & mean $\dep$ & random-image $\dep$ \\
\midrule
POPE          & 0.887 & L15 $[14, 21]$ & L20 $[19, 23]$ & L20 $[19, 23]$ \\
BLINK-spatial & 0.832 & L19 $[17, 19]$ & L19 $[19, 22]$ & L19 $[19, 22]$ \\
BLINK-depth   & 0.710 & L18 $[18, 21]$ & L19 $[18, 22]$ & L19 $[17, 22]$ \\
MMBench       & 0.890 & L19 $[17, 20]$ & L19 $[18, 20]$ & L19 $[18, 20]$ \\
ScienceQA     & 0.987 & L19 $[19, 20]$ & L20 $[19, 20]$ & L20 $[19, 20]$ \\
GQA           & 0.593 & L27 $[24, 33]$ & L32 $[26, 34]$ & L33 $[27, 35]$ \\
TextVQA       & 0.810 & L33 $[32, 34]$ & L33 $[32, 34]$ & L33 $[32, 34]$ \\
DocVQA        & 0.937 & L33 $[32, 33]$ & L33 $[33, 34]$ & L33 $[33, 34]$ \\
\bottomrule
\end{tabular}
\end{suppwidth}
\end{table}

The five tasks with fixed answer options have depths between layers 15
and 20 across these methods. By contrast, GQA, TextVQA, and DocVQA have later depths
(Figure~\ref{fig:app-dotrange}; Table~\ref{tab:replacement-operators-appendix}). GQA is the most sensitive
to the replacement: its depth is 27 under Zero, 32 under Mean, and 33
under Random image. The exact depth therefore depends on the intervention,
but the separation between the two groups persists.

\FloatBarrier
\section{Guided answer space on the same examples}
\label{app:fixed-target}

\subsection{Candidate construction and paired comparisons}

The controlled TextVQA and GQA comparisons keep the image, question,
and target answer fixed. Each condition uses the same 300 examples per
task, sampled with seed 20260525 and paired by source ID. Two-choice
selection presents the correct answer and one distractor. For TextVQA,
the distractor is sampled from normalized answers to other images; for
GQA, it is sampled from answers to other questions. The correct candidate
is assigned to A or B at random, with equal probability. The model returns
the option label, which is scored against that assignment.

The two-choice prompt is:
\begin{quote}\normalsize\ttfamily
Question: \{question\}\\
A) \{answer A\}\\
B) \{answer B\}\\
Answer with a single letter from A to B.
\end{quote}

\begin{table}[!htbp]
\centering
\normalsize
\caption{\textbf{The GAS and normalized dependency depth.} TextVQA and GQA use the same 300 examples in both conditions. MMBench compares full set selection with open-ended answering on initially correct examples; Table~\ref{tab:mmbench-reverse} holds that subset fixed. $\Delta$ is after minus before.}
\label{tab:interface-shifts}
\begin{suppwidth}
\begin{tabular}{lccccccccc}
\toprule
& \multicolumn{3}{c}{\shortstack{TextVQA\\open-ended $\rightarrow$ two-choice}} & \multicolumn{3}{c}{\shortstack{GQA\\open-ended $\rightarrow$ two-choice}} & \multicolumn{3}{c}{\shortstack{MMBench\\MC $\rightarrow$ open-ended}} \\
\cmidrule(lr){2-4}\cmidrule(lr){5-7}\cmidrule(l){8-10}
Model & before & after & $\Delta$ & before & after & $\Delta$ & before & after & $\Delta$ \\
\midrule
LLaVA-OV-Qwen2-0.5B & 0.96 & 0.54 & -0.42 & 0.88 & 0.54 & -0.33 & 0.54 & 0.96 & 0.42 \\
LLaVA-OV-Qwen2-7B & 1.00 & 0.54 & -0.46 & 0.82 & 0.54 & -0.29 & 0.57 & $1.00$ & 0.43 \\
LLaVA-OV-1.5-4B & 0.94 & 0.44 & -0.50 & 0.75 & 0.28 & -0.47 & 0.53 & 0.86 & 0.33 \\
LLaVA-OV-1.5-8B & 0.94 & 0.39 & -0.56 & 0.69 & 0.39 & -0.31 & 0.53 & 0.75 & 0.22 \\
Qwen2-VL-2B & 0.82 & 0.36 & -0.46 & 0.82 & 0.43 & -0.39 & 0.50 & $1.00$ & 0.50 \\
Qwen2-VL-7B & 0.96 & 0.54 & -0.43 & 0.89 & 0.50 & -0.39 & 0.57 & $1.00$ & 0.43 \\
Qwen2.5-VL-3B & 0.94 & 0.50 & -0.44 & 0.92 & 0.50 & -0.42 & 0.61 & 0.94 & 0.33 \\
Qwen2.5-VL-7B & 0.96 & 0.54 & -0.43 & 0.96 & 0.57 & -0.39 & 0.54 & $1.00$ & 0.46 \\
InternVL3-1B & 0.92 & 0.50 & -0.42 & 0.96 & 0.29 & -0.67 & 0.54 & $1.00$ & 0.46 \\
InternVL3-8B & 0.96 & 0.61 & -0.36 & 0.79 & 0.61 & -0.18 & 0.61 & 0.96 & 0.36 \\
InternVL3-14B & 0.92 & 0.46 & -0.46 & 0.77 & 0.54 & -0.23 & 0.54 & $1.00$ & 0.46 \\
\midrule
\textbf{Median} & \textbf{0.94} & \textbf{0.50} & \textbf{-0.44} & \textbf{0.82} & \textbf{0.50} & \textbf{-0.39} & \textbf{0.54} & $\mathbf{1.00}$ & \textbf{0.43} \\
\bottomrule
\end{tabular}
\end{suppwidth}
\end{table}

On the same TextVQA and GQA examples in both answering settings, open-ended answering has the later
depth in all 22 model-task combinations
(Table~\ref{tab:interface-shifts}). The median normalized difference is
0.42, supporting Conjecture~\ref{conj:answer-space} in the comparisons of
Section~\ref{sec:matched}. We compute each model's difference before taking
the median; this summary can therefore differ from the difference
between the two condition medians.

\begin{table}[!htbp]
\centering
\normalsize
\caption{\textbf{GAS effects and task differences.} Values are absolute differences in normalized depth. GAS effects compare open-ended answering and two-choice selection within a task; task effects compare TextVQA and GQA within a setting. Each median uses all eleven models.}
\label{tab:symmetric}
\begin{tabular}{lcccc}
\toprule
& \multicolumn{2}{c}{GAS effect (same task)} & \multicolumn{2}{c}{Task effect (same setting)} \\
\cmidrule(lr){2-3}\cmidrule(l){4-5}
Model & TextVQA & GQA & \shortstack{under two-choice\\selection} & under original \\
\midrule
LLaVA-OV-Qwen2-0.5B & 0.42 & 0.33 & 0.00 & 0.08 \\
LLaVA-OV-Qwen2-7B & 0.46 & 0.29 & 0.00 & 0.18 \\
LLaVA-OV-1.5-4B & 0.50 & 0.47 & 0.17 & 0.19 \\
LLaVA-OV-1.5-8B & 0.56 & 0.31 & 0.00 & 0.25 \\
Qwen2-VL-2B & 0.46 & 0.39 & 0.07 & 0.00 \\
Qwen2-VL-7B & 0.43 & 0.39 & 0.04 & 0.07 \\
Qwen2.5-VL-3B & 0.44 & 0.42 & 0.00 & 0.03 \\
Qwen2.5-VL-7B & 0.43 & 0.39 & 0.04 & 0.00 \\
InternVL3-1B & 0.42 & 0.67 & 0.21 & 0.04 \\
InternVL3-8B & 0.36 & 0.18 & 0.00 & 0.18 \\
InternVL3-14B & 0.46 & 0.23 & 0.08 & 0.15 \\
\midrule
\textbf{Median} & \textbf{0.44} & \textbf{0.39} & \textbf{0.04} & \textbf{0.08} \\
\bottomrule
\end{tabular}
\end{table}

The magnitude of this effect is also informative. In
Table~\ref{tab:symmetric}, the median TextVQA--GQA difference is 0.08 under
original prompts and 0.04 under two-choice selection. By comparison, supplying
the GAS within a task produces larger median shifts: 0.44 for
TextVQA and 0.39 for GQA. 

The exact task ordering, however, varies with the evaluation sample. In the comparison with and without the GAS, TextVQA has the later open-ended depth $\ell_{\mathrm{open}}$ in
eight of the eleven task comparisons, an equal depth in two, and
an earlier depth in one. The original benchmark samples in
Appendix~\ref{app:per-cell} give a later TextVQA depth in all eleven comparisons.

\subsection{Image dependence and harder distractors}

To quantify the image's contribution to two-choice selection,
we replace each image with Gaussian noise while keeping the
question, candidates, option order, and scoring unchanged. The noise image
has the same dimensions as the original. Pixel values are drawn from a
Gaussian distribution with mean 127.5 and standard deviation 52.0,
clipped to $[0,255]$, and converted to unsigned 8-bit RGB values.
A fixed seed is used for each example. Input and feature norms are not
rescaled. The same noise construction is used for Transfer.

\begin{table}[!htbp]
\centering
\normalsize
\setlength{\tabcolsep}{4pt}
\caption{\textbf{Image contribution to two-choice selection.} Each pair uses the same 300 examples with the original image and Gaussian noise. $\Delta$ is clean minus noise accuracy. $n_{\mathrm{img}}$ counts answers correct with the original image and incorrect with noise. Accuracies and differences are proportions.}
\label{tab:ab-image-control}
\begin{suppwidth}
\begin{tabular}{lrrrr}
\toprule
\multicolumn{5}{l}{\textbf{TextVQA}} \\
Model & clean & noise & $\Delta$ & $n_{\mathrm{img}}$ \\
\midrule
LLaVA-OV-Qwen2-0.5B & $0.820$ & $0.523$ & $+0.297$ & 100 \\
LLaVA-OV-Qwen2-7B & $0.973$ & $0.687$ & $+0.287$ & 90 \\
LLaVA-OV-1.5-4B & $0.983$ & $0.763$ & $+0.220$ & 68 \\
LLaVA-OV-1.5-8B & $0.977$ & $0.720$ & $+0.257$ & 80 \\
Qwen2-VL-2B & $0.973$ & $0.633$ & $+0.340$ & 106 \\
Qwen2-VL-7B & $0.983$ & $0.723$ & $+0.260$ & 81 \\
Qwen2.5-VL-3B & $0.967$ & $0.797$ & $+0.170$ & 53 \\
Qwen2.5-VL-7B & $0.967$ & $0.810$ & $+0.157$ & 50 \\
InternVL3-1B & $0.950$ & $0.673$ & $+0.277$ & 88 \\
InternVL3-8B & $0.987$ & $0.710$ & $+0.277$ & 84 \\
InternVL3-14B & $0.967$ & $0.777$ & $+0.190$ & 62 \\
\midrule
\multicolumn{5}{l}{\textbf{GQA}} \\
Model & clean & noise & $\Delta$ & $n_{\mathrm{img}}$ \\
\midrule
LLaVA-OV-Qwen2-0.5B & $0.923$ & $0.777$ & $+0.147$ & 51 \\
LLaVA-OV-Qwen2-7B & $0.960$ & $0.863$ & $+0.097$ & 34 \\
LLaVA-OV-1.5-4B & $0.970$ & $0.887$ & $+0.083$ & 29 \\
LLaVA-OV-1.5-8B & $0.960$ & $0.853$ & $+0.107$ & 36 \\
Qwen2-VL-2B & $0.957$ & $0.797$ & $+0.160$ & 52 \\
Qwen2-VL-7B & $0.980$ & $0.873$ & $+0.107$ & 35 \\
Qwen2.5-VL-3B & $0.970$ & $0.890$ & $+0.080$ & 30 \\
Qwen2.5-VL-7B & $0.980$ & $0.923$ & $+0.057$ & 18 \\
InternVL3-1B & $0.957$ & $0.857$ & $+0.100$ & 36 \\
InternVL3-8B & $0.973$ & $0.867$ & $+0.107$ & 38 \\
InternVL3-14B & $0.977$ & $0.860$ & $+0.117$ & 37 \\
\bottomrule
\end{tabular}
\end{suppwidth}
\end{table}

Importantly, original-image accuracy exceeds noise-image accuracy in all 22 pairs
(Table~\ref{tab:ab-image-control}). The mean difference is 17.7~pp, with a 95\% bootstrap interval of $[14.2,21.2]$ obtained by
resampling model-task pairs. The task means are 24.8 points for TextVQA
($[21.6,28.0]$) and 10.5 for GQA ($[9.0,12.2]$). These accuracy
differences establish that visual input contributes substantially to
two-choice selection on both tasks.

\begin{figure}[!htbp]
\centering
\includegraphics[width=\textwidth]{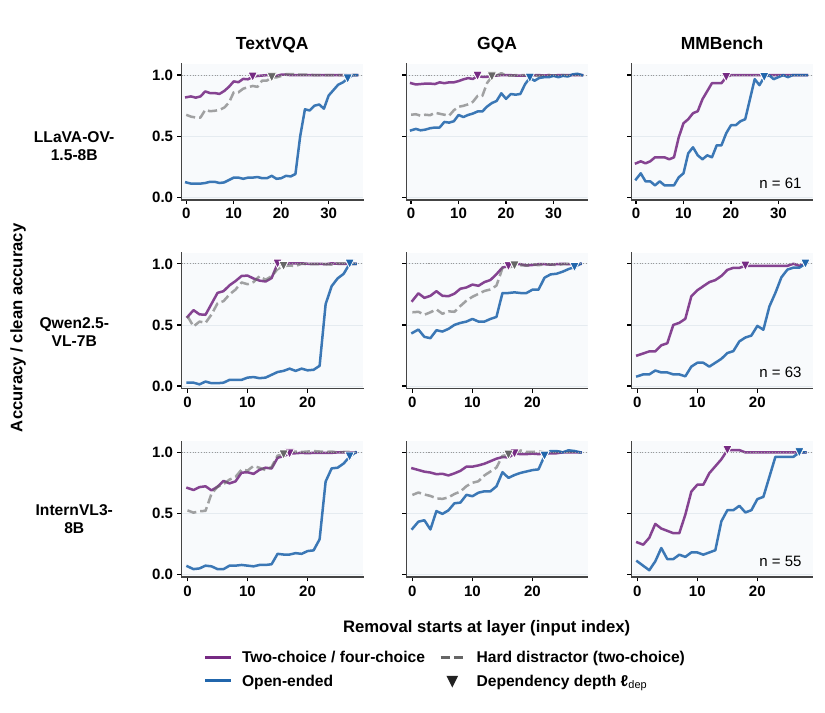}
\caption{\textbf{Visual token removal under different answer requirements.}
Accuracy is relative to each condition's clean baseline; markers indicate
$\dep$. TextVQA/GQA use the same 300 examples across conditions. MMBench
uses the same initially correct open-ended examples.}
\label{fig:app-matched-curves}
\end{figure}

We further test whether the depth ordering persists with harder
alternatives. The AutoConverter condition uses a distractor generated by
Qwen3.6-27B, conditioned on the
image content, question, and correct answer. Generation uses vLLM with
a maximum of 1,024 tokens, temperature 0.7, top-$p$ 0.8, and top-$k$ 20.
The examples, two-choice prompt, and option order randomization match the
in-dataset distractor condition. On the three models in
Figure~\ref{fig:app-matched-curves}, these distractors reduce clean
selection accuracy; nevertheless, selection still has an earlier dependency depth
than open-ended answering.

{
\paragraph{Questions that require the image in both settings.}
\label{app:image-dependent}
We also compare open-ended answering and two-choice selection on
questions that neither can answer from the text alone. To this end, we
retain the TextVQA questions that both answer correctly with the original
image and incorrectly with a uniform gray image. Selection uses a distractor of the
same answer type, and with the gray image the model must choose this
distractor in both option orders, which ensures that the distractors are plausible
without the image. Depth is the sustained-crossing depth with an allowed drop of
5~points (Appendix~\ref{app:measurement}).

\begin{table}[!htbp]
\centering\normalsize
\caption{\textbf{Dependency depth on TextVQA questions that require the image in both settings.} Depths are divided by $L$; the gap is open-ended minus selection depth, with a paired 95\% bootstrap interval over questions.}
\label{tab:image-dependent}
\begin{tabular}{lrrrr}
\toprule
Model & $n$ & Selection depth & Open-ended depth & Gap [95\% CI] \\
\midrule
LLaVA-OV-1.5-8B & 24 & 0.44 & 0.94 & 0.50 [0.28, 0.58] \\
Qwen2.5-VL-7B & 24 & 0.57 & 0.93 & 0.36 [0.07, 0.39] \\
InternVL3-8B & 19 & 0.57 & 0.96 & 0.39 [0.29, 0.39] \\
\bottomrule
\end{tabular}
\end{table}

On these questions, selection depends on visual tokens through 0.36--0.50
of model depth fewer layers than open-ended answering
(Table~\ref{tab:image-dependent}), consistent with the median difference of
0.42 in Section~\ref{sec:matched}. The same ordering appears when
image-dependent questions are identified with the image of another TextVQA
question instead of the gray image, when both replacement images must lead
to failure, and when the allowed drop is 2 or 10 points.
}

\subsection{Selection with answer-text output}

Providing candidates and requiring an option label are distinct changes
to the answering task. To examine selection with a textual response, the
answer-text condition provides the correct answer and a distractor but
asks for the selected answer in words:
\begin{quote}\normalsize\ttfamily\raggedright
Question: \{question\}. The correct answer is one of:
\{correct answer\}, \{distractor\}. Reply with the answer in full words.
\end{quote}
This experiment uses 300 examples per task and model, with the same
substring matching rule as its open-ended evaluation. Its answer-text and label
comparisons are reported in Appendix~\ref{app:output-form-recovery}.
These samples are evaluated separately from the paired two-choice experiment
above, so depths from the two experiments are not treated as paired
effects of output format. To isolate that effect, the factorial experiment
in Appendix~\ref{app:asb-two} provides a controlled comparison.

\begin{table}[!htbp]
\centering
\normalsize
\setlength{\tabcolsep}{4pt}
\caption{\textbf{Answer-text selection with candidates in the prompt.} Accuracies are proportions. $A^B$ is the matching no-image accuracy; $n_{\mathrm{img}}$ counts examples correct with the image and incorrect without it. Depths are layer indices on all 300 examples or this subset. $\dagger$ marks a clean/no-image gap below 0.05.}
\label{tab:optfree}
\begin{tabular}{lrrrrr}
\toprule
\multicolumn{6}{l}{\textbf{TextVQA}} \\
Model & clean & $A^B$ & $n_{\mathrm{img}}$
& $\dep$(full) & $\dep$(image-dep) \\
\midrule
LLaVA-OV-Qwen2-0.5B & $0.40$ & $0.23$ & $76$ & $22$ & $24$ \\
LLaVA-OV-Qwen2-7B & $0.82$ & $0.45$ & $129$ & $19$ & $27$ \\
LLaVA-OV-1.5-4B & $0.84$ & $0.49$ & $120$ & $13$ & $21$ \\
LLaVA-OV-1.5-8B & $0.90$ & $0.73$ & $68$ & $10$ & $21$ \\
Qwen2-VL-2B & $0.87$ & $0.54$ & $114$ & $18$ & $26$ \\
Qwen2-VL-7B & $0.84$ & $0.59$ & $99$ & $15$ & $27$ \\
Qwen2.5-VL-3B & $0.83$ & $0.72$ & $56$ & $33$ & $33$ \\
Qwen2.5-VL-7B & $0.72$ & $0.55$ & $61$ & $15$ & $28$ \\
InternVL3-1B & $0.84$ & $0.65$ & $74$ & $4$ & $15$ \\
InternVL3-8B & $0.82$ & $0.58$ & $88$ & $15$ & $27$ \\
InternVL3-14B & $0.95$ & $0.81$ & $51$ & $21$ & $25$ \\
\midrule
\multicolumn{6}{l}{\textbf{GQA}} \\
Model & clean & $A^B$ & $n_{\mathrm{img}}$
& $\dep$(full) & $\dep$(image-dep) \\
\midrule
LLaVA-OV-Qwen2-0.5B$^{\dagger}$ & $0.57$ & $0.53$ & $48$ & $5$ & $24$ \\
LLaVA-OV-Qwen2-7B & $0.91$ & $0.77$ & $58$ & $10$ & $26$ \\
LLaVA-OV-1.5-4B & $0.93$ & $0.78$ & $51$ & $9$ & $22$ \\
LLaVA-OV-1.5-8B & $0.94$ & $0.86$ & $33$ & $0$ & $17$ \\
Qwen2-VL-2B & $0.90$ & $0.72$ & $61$ & $15$ & $16$ \\
Qwen2-VL-7B & $0.90$ & $0.80$ & $47$ & $15$ & $27$ \\
Qwen2.5-VL-3B$^{\dagger}$ & $0.92$ & $0.90$ & $17$ & $22$ & $22$ \\
Qwen2.5-VL-7B$^{\dagger}$ & $0.88$ & $0.87$ & $28$ & $15$ & $21$ \\
InternVL3-1B & $0.88$ & $0.79$ & $38$ & $14$ & $14$ \\
InternVL3-8B & $0.95$ & $0.78$ & $55$ & $2$ & $17$ \\
InternVL3-14B & $0.96$ & $0.89$ & $29$ & $19$ & $25$ \\
\bottomrule
\end{tabular}
\end{table}

Table~\ref{tab:optfree} also restricts evaluation to examples answered
correctly with the image but incorrectly in the corresponding no-image
condition. Depth can increase on this subset because answers that can be
produced without the image no longer contribute to the measurement.
Because subset sizes vary from 17 to 129 examples, the finite-sample
threshold adjustment is relevant. The no-image accuracies in this table
belong to this answer-text experiment and are separate from the
benchmark controls in Appendix~\ref{app:validity}.

\subsection{Removing the options from MMBench}
\label{app:open-stability}

MMBench tests the reverse change in the answer space: we remove the four
options and ask for the same target answer in words. To compare dependence
on visual states for questions the model can answer in this setting,
we identify the examples answered correctly under the clean open-ended
prompt. For LLaVA-OV-1.5-8B, this subset contains 61 of 300 examples
(accuracy 0.203) under the substring matching rule.

The MMBench columns from the eleven models in Table~\ref{tab:interface-shifts}
compare selection on the full set with open-ended answering restricted
to initially correct answers. To isolate the comparison with and without the GAS
from this difference in evaluation subsets, Table~\ref{tab:mmbench-reverse}
evaluates both settings on the same examples answered correctly under
the clean open-ended prompt for each of three models.

\begin{table}[!htbp]
\centering
\normalsize
\caption{\textbf{MMBench comparison on identical subsets.} Both conditions use the examples answered correctly under the clean open-ended prompt.}
\label{tab:mmbench-reverse}
\begin{tabular}{lrrrrrr}
\toprule
Model & $n_{\mathrm{correct}}$ & $L$ & original MC & open-ended & shift & shift$/L$ \\
\midrule
LLaVA-OV-1.5-8B & 61 & 36 & L19 & L27 & +8 & 0.22 \\
Qwen2.5-VL-7B & 63 & 28 & L18 & L28 & +10 & 0.36 \\
InternVL3-8B & 55 & 28 & L15 & L27 & +12 & 0.43 \\
\bottomrule
\end{tabular}
\end{table}

Importantly, the later open-ended dependence persists on the shared subsets.
Selection depths are 19, 18, and 15, compared with 19, 15, and 17 on the
full selection sets. Open-ended depths are 27 for LLaVA-OV-1.5-8B and
InternVL3-8B, and 28 for Qwen2.5-VL-7B.

\FloatBarrier
\subsection{Extension to DocVQA}
\label{app:docvqa-matched}

We repeat the open-ended versus two-choice comparison on DocVQA to examine
whether the pattern extends to document questions. Each condition uses
the same 300 examples, with a distractor sampled from other DocVQA
answers. The image, question, and target answer remain unchanged.

\begin{table}[H]
\centering
\normalsize
\setlength{\tabcolsep}{4pt}
\caption{\textbf{The GAS on DocVQA.} Depths are divided by $L$. Each DocVQA comparison uses the same 300 examples in both conditions. TextVQA selection depths are shown as a reference from the separate comparison with and without the GAS.}
\label{tab:docvqa-matched}
\begin{suppwidth}
\begin{tabular}{lccc}
\toprule
Model & \shortstack{DocVQA\\two-choice} & \shortstack{DocVQA\\open-ended} & \shortstack{TextVQA\\two-choice} \\
\midrule
LLaVA-OV-Qwen2-0.5B & $1.00$ & $1.00$ & $0.54$ \\
LLaVA-OV-Qwen2-7B & $0.61$ & $1.00$ & $0.54$ \\
LLaVA-OV-1.5-4B & $0.44$ & $0.94$ & $0.44$ \\
LLaVA-OV-1.5-8B & $0.44$ & $0.92$ & $0.39$ \\
Qwen2-VL-2B & $0.57$ & $0.93$ & $0.36$ \\
Qwen2-VL-7B & $0.54$ & $1.00$ & $0.54$ \\
Qwen2.5-VL-3B & $0.58$ & $0.94$ & $0.50$ \\
Qwen2.5-VL-7B & $0.61$ & $1.00$ & $0.54$ \\
InternVL3-1B & $0.54$ & $1.00$ & $0.50$ \\
InternVL3-8B & $0.61$ & $1.00$ & $0.61$ \\
InternVL3-14B & $0.65$ & $1.00$ & $0.46$ \\
\bottomrule
\end{tabular}
\end{suppwidth}
\end{table}

Selection has an earlier dependency depth in ten of the eleven models;
LLaVA-OV-Qwen2-0.5B has depth $L$ in both settings. In the other ten models,
selection depths range from $0.44L$ to $0.65L$, compared with open-ended
depths between $0.92L$ and $L$. These results therefore extend the effect
of the GAS to document questions.

\FloatBarrier
\section{Earlier visual representations support later answers}
\label{app:earlier-support}

Conjecture~\ref{conj:intermediate-evidence} concerns how much visual support
for open-ended answering is already available in intermediate
representations. We test
this contribution at the selection dependency depth $\ell_{\mathrm{sel}}$
using representations
from the original open-ended prompt. Transfer measures their contribution,
and Freeze tests the benefit of retaining them without further updates\rev{;
we then apply both to the questions that each model originally answers
incorrectly}. Verification, answer likelihoods, \rev{selection with visual
states computed without candidates,} and linear probes provide complementary
readouts of information relevant to answering.

\subsection{Transfer under the original open-ended prompt}
\label{app:visual-state-transfer}

To measure the contribution of earlier visual states to open-ended
answering, we compare Clean, Noise, and Transfer. For each example, Clean
uses the original image, whereas Noise uses a Gaussian noise image of the same
dimensions. Both use the original open-ended
prompt. At the input to $\ell_{\mathrm{sel}}$, Transfer replaces the
Noise run's visual states once with those recorded from the corresponding
Clean run. The remaining computation and answer generation then continue
normally. Clean and Noise visual spans must have matching positions and
shapes. As implementation checks, transfers from Clean to Clean and from
Noise to Noise reproduce the original outputs.

\begin{table}[!htbp]
\centering
\normalsize
\setlength{\tabcolsep}{4pt}
\caption{\textbf{Transfer improves open-ended answers with noisy images.} Clean visual states are transferred once at $\ell_{\mathrm{sel}}$. All conditions use the same 300 examples per pair. $\Delta=A^{\mathrm{transfer}}-A^{\mathrm{noise}}$; recovery is $\Delta/(A^{\mathrm{clean}}-A^{\mathrm{noise}})$. Values are proportions.}
\label{tab:visual-state-transfer}
\begin{suppwidth}
\begin{tabular}{lcccccc}
\toprule
\multicolumn{7}{l}{\textbf{TextVQA}} \\
Model & $\ell_{\mathrm{sel}}$ & clean & noise & transfer & $\Delta$ & recovery \\
\midrule
LLaVA-OV-Qwen2-0.5B & $13$ & $0.373$ & $0.020$ & $0.220$ & $+0.200$ & $0.57$ \\
LLaVA-OV-Qwen2-7B & $15$ & $0.560$ & $0.023$ & $0.443$ & $+0.420$ & $0.78$ \\
LLaVA-OV-1.5-4B & $16$ & $0.660$ & $0.043$ & $0.587$ & $+0.543$ & $0.88$ \\
LLaVA-OV-1.5-8B & $14$ & $0.680$ & $0.060$ & $0.637$ & $+0.577$ & $0.93$ \\
Qwen2-VL-2B & $10$ & $0.660$ & $0.023$ & $0.573$ & $+0.550$ & $0.86$ \\
Qwen2-VL-7B & $15$ & $0.700$ & $0.047$ & $0.520$ & $+0.473$ & $0.72$ \\
Qwen2.5-VL-3B & $18$ & $0.683$ & $0.057$ & $0.563$ & $+0.507$ & $0.81$ \\
Qwen2.5-VL-7B & $15$ & $0.727$ & $0.070$ & $0.587$ & $+0.517$ & $0.79$ \\
InternVL3-1B & $12$ & $0.527$ & $0.050$ & $0.347$ & $+0.297$ & $0.62$ \\
InternVL3-8B & $17$ & $0.587$ & $0.033$ & $0.410$ & $+0.377$ & $0.68$ \\
InternVL3-14B & $22$ & $0.613$ & $0.050$ & $0.557$ & $+0.507$ & $0.90$ \\
\midrule
\multicolumn{7}{l}{\textbf{GQA}} \\
Model & $\ell_{\mathrm{sel}}$ & clean & noise & transfer & $\Delta$ & recovery \\
\midrule
LLaVA-OV-Qwen2-0.5B & $13$ & $0.490$ & $0.293$ & $0.407$ & $+0.113$ & $0.58$ \\
LLaVA-OV-Qwen2-7B & $15$ & $0.590$ & $0.303$ & $0.467$ & $+0.163$ & $0.57$ \\
LLaVA-OV-1.5-4B & $10$ & $0.587$ & $0.303$ & $0.567$ & $+0.263$ & $0.93$ \\
LLaVA-OV-1.5-8B & $14$ & $0.583$ & $0.303$ & $0.553$ & $+0.250$ & $0.89$ \\
Qwen2-VL-2B & $12$ & $0.580$ & $0.287$ & $0.457$ & $+0.170$ & $0.58$ \\
Qwen2-VL-7B & $14$ & $0.600$ & $0.333$ & $0.537$ & $+0.203$ & $0.76$ \\
Qwen2.5-VL-3B & $18$ & $0.600$ & $0.360$ & $0.563$ & $+0.203$ & $0.85$ \\
Qwen2.5-VL-7B & $16$ & $0.613$ & $0.387$ & $0.500$ & $+0.113$ & $0.50$ \\
InternVL3-1B & $7$ & $0.567$ & $0.320$ & $0.487$ & $+0.167$ & $0.68$ \\
InternVL3-8B & $17$ & $0.577$ & $0.283$ & $0.383$ & $+0.100$ & $0.34$ \\
InternVL3-14B & $26$ & $0.640$ & $0.310$ & $0.463$ & $+0.153$ & $0.46$ \\
\bottomrule
\end{tabular}
\end{suppwidth}
\end{table}

Crucially, Transfer improves open-ended accuracy in all 22 pairs
(Table~\ref{tab:visual-state-transfer}). The mean gain is 45.2~pp for TextVQA and 17.3 for GQA. Their 95\% bootstrap intervals,
resampling model-task pairs, are $[38.0,51.2]$ and $[14.3,20.3]$.
Recovery divides each gain by that pair's Clean--Noise accuracy gap,
as defined in Eq.~(\ref{eq:transfer-recovery}); its median across pairs
is 0.74.

\paragraph{Pooling and layer-wise results.}
For each task, pooled recovery divides the sum of Transfer gains by the
sum of Clean--Noise gaps across models:
\begin{equation}
R_{\mathrm{pool}}=
\frac{\sum_m\left[A_m^{\mathrm{transfer}}(\ell_{\mathrm{sel},m})-
A_m^{\mathrm{noise}}\right]}
{\sum_m\left[A_m^{\mathrm{clean}}-A_m^{\mathrm{noise}}\right]}.
\end{equation}
With 300 examples in every pair, pooled recovery is 79\% for TextVQA
and 65\% for GQA. These estimates differ from the mean of individual
recovery ratios because the Clean--Noise gaps have different sizes.

To locate the recovery relative to $\ell_{\mathrm{sel}}$, we also transfer
at every decoder-layer input. Transfer at layer 0
reproduces Clean; the endpoint $L$ applies no transfer and reproduces
Noise. Values at $\ell_{\mathrm{sel}}$ match
Table~\ref{tab:visual-state-transfer}. At that depth, recovery is at least
50\% for all eleven TextVQA pairs and nine GQA pairs. The layer scan
50\% recovery boundary lies after $\ell_{\mathrm{sel}}$ in 20 of 22
pairs and before $\ell_{\mathrm{open}}$ in all 22 pairs. The full curves appear in
Figure~\ref{fig:target-to-completion}a. Recovery generally decreases at
later transfer layers.

\paragraph{Text token transfer.}
To compare visual and text contributions at the same layer, we transfer
the Clean states of all prompt tokens after the image at layer 14 on
LLaVA-OV-1.5-8B with TextVQA. Across 300 examples,
Clean, Noise, text token transfer, and visual token transfer have
accuracies of 0.680, 0.060, 0.063, and 0.637. The text transfer gain is
0.003, with a paired example bootstrap interval of $[-0.020,0.027]$.
It recovers 0.5\% of the Clean--Noise gap, compared with 93.0\% for
visual transfer. Thus, in this setting, transferring visual states
accounts for the large recovery, while transferring text states at the
same layer has little effect.

\subsection{Freeze and continued access to visual representations}
\label{app:continued-use}

Having established the contribution of earlier visual states through
Transfer, we use Freeze to test the benefit of retaining them without
further updates. Starting at layer $k$, we record its
input visual states and supply these same values at each subsequent
layer input. Meanwhile, the text states continue to update. For comparison,
Zero replaces the visual
states with zeros at the same layers. Both conditions use the original
image and open-ended prompt.

\begin{table}[!htbp]
\centering
\normalsize
\setlength{\tabcolsep}{4pt}
\caption{\textbf{Freeze supports open-ended answering at the selection depth.} Freeze and Zero start at $\ell_{\mathrm{sel}}$ and use the same 300 examples per pair. $\Delta=A^{\mathrm{freeze}}-A^{\mathrm{zero}}$; recovery is $\Delta/(A^{\mathrm{clean}}-A^{\mathrm{zero}})$. Values are proportions.}
\label{tab:app-freeze-zero}
\begin{suppwidth}
\begin{tabular}{lcccccc}
\toprule
\multicolumn{7}{l}{\textbf{TextVQA}} \\
Model & $\ell_{\mathrm{sel}}$ & clean & zero & freeze & $\Delta$ & recovery \\
\midrule
LLaVA-OV-Qwen2-0.5B & $13$ & $0.323$ & $0.053$ & $0.227$ & $+0.173$ & $0.64$ \\
LLaVA-OV-Qwen2-7B & $15$ & $0.520$ & $0.063$ & $0.367$ & $+0.303$ & $0.66$ \\
LLaVA-OV-1.5-4B & $16$ & $0.607$ & $0.063$ & $0.490$ & $+0.427$ & $0.79$ \\
LLaVA-OV-1.5-8B & $14$ & $0.610$ & $0.087$ & $0.410$ & $+0.323$ & $0.62$ \\
Qwen2-VL-2B & $10$ & $0.617$ & $0.030$ & $0.523$ & $+0.493$ & $0.84$ \\
Qwen2-VL-7B & $15$ & $0.660$ & $0.057$ & $0.590$ & $+0.533$ & $0.88$ \\
Qwen2.5-VL-3B & $18$ & $0.640$ & $0.047$ & $0.393$ & $+0.347$ & $0.58$ \\
Qwen2.5-VL-7B & $15$ & $0.660$ & $0.063$ & $0.617$ & $+0.553$ & $0.93$ \\
InternVL3-1B & $12$ & $0.543$ & $0.060$ & $0.240$ & $+0.180$ & $0.37$ \\
InternVL3-8B & $17$ & $0.547$ & $0.083$ & $0.467$ & $+0.383$ & $0.83$ \\
InternVL3-14B & $22$ & $0.560$ & $0.073$ & $0.350$ & $+0.277$ & $0.57$ \\
\midrule
\multicolumn{7}{l}{\textbf{GQA}} \\
Model & $\ell_{\mathrm{sel}}$ & clean & zero & freeze & $\Delta$ & recovery \\
\midrule
LLaVA-OV-Qwen2-0.5B & $13$ & $0.523$ & $0.390$ & $0.413$ & $+0.023$ & $0.17$ \\
LLaVA-OV-Qwen2-7B & $15$ & $0.583$ & $0.460$ & $0.537$ & $+0.077$ & $0.62$ \\
LLaVA-OV-1.5-4B & $10$ & $0.610$ & $0.413$ & $0.490$ & $+0.077$ & $0.39$ \\
LLaVA-OV-1.5-8B & $14$ & $0.640$ & $0.410$ & $0.600$ & $+0.190$ & $0.83$ \\
Qwen2-VL-2B & $12$ & $0.580$ & $0.373$ & $0.547$ & $+0.173$ & $0.84$ \\
Qwen2-VL-7B & $14$ & $0.627$ & $0.420$ & $0.577$ & $+0.157$ & $0.76$ \\
Qwen2.5-VL-3B & $18$ & $0.613$ & $0.403$ & $0.560$ & $+0.157$ & $0.75$ \\
Qwen2.5-VL-7B & $16$ & $0.593$ & $0.447$ & $0.583$ & $+0.137$ & $0.93$ \\
InternVL3-1B & $7$ & $0.570$ & $0.317$ & $0.423$ & $+0.107$ & $0.42$ \\
InternVL3-8B & $17$ & $0.607$ & $0.493$ & $0.583$ & $+0.090$ & $0.79$ \\
InternVL3-14B & $26$ & $0.600$ & $0.527$ & $0.570$ & $+0.043$ & $0.59$ \\
\bottomrule
\end{tabular}
\end{suppwidth}
\end{table}

\begin{samepage}
At the independently measured $\ell_{\mathrm{sel}}$, Freeze outperforms
Zero in all 22 pairs (Table~\ref{tab:app-freeze-zero}). The median gain
across pairs is 17.7~pp, and the median recovered fraction of the
Clean--Zero gap is 0.71. Task-specific median recovery is 66.4\% for
TextVQA and 74.6\% for GQA. Absolute gains are larger on TextVQA because
Zero causes a larger initial loss. Resampling pairs gives a 95\%
interval of $[0.173,0.305]$ for the overall mean gain; task intervals
are $[0.290,0.437]$ and $[0.081,0.142]$. These comparisons use each
experiment's own clean baseline and all 300 examples. Thus, continued
access to fixed intermediate states supports open-ended answering across
the evaluated models and tasks.
\end{samepage}

\begin{figure}[!htbp]
\centering
\includegraphics[width=\textwidth]{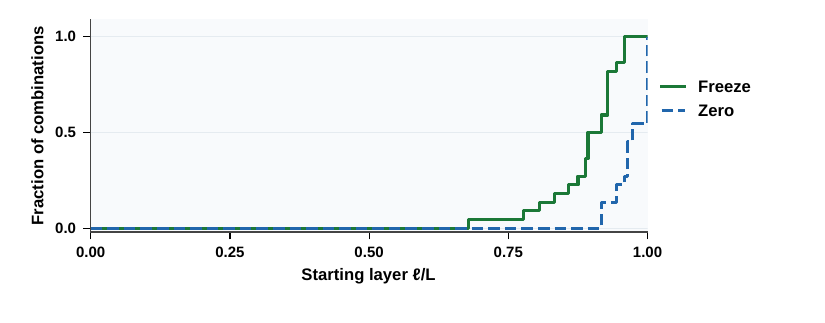}
\caption{\textbf{Freeze retains initially correct answers from earlier layers.}
Fraction of the 22 model-task combinations reaching the retention threshold
(Eq.~\ref{eq:app-retention}) by each starting depth $\ell/L$.
Each condition uses its own initially correct subset.}
\label{fig:app-freeze-depths}
\end{figure}

To complement the full set gains at $\ell_{\mathrm{sel}}$, the layer scan
control tracks retention on initially correct answers. Freeze reaches
this retention threshold before $L$ in all 22 pairs, compared with 12 for
Zero. Before the final decoder-layer input $L-1$, Freeze reaches the
threshold in 20 pairs, compared with five for Zero.
Figure~\ref{fig:app-freeze-depths} shows the full depth distributions.

{
\subsection{Intermediate evidence on original errors}
\label{app:original-errors}

To examine the questions that a model answers incorrectly, we stratify the
TextVQA questions of Tables~\ref{tab:visual-state-transfer}
and~\ref{tab:app-freeze-zero} by the score of each model's original
open-ended answer in the same experiment, setting aside questions with
partial scores.

\begin{table}[!htbp]
\centering\normalsize
\caption{\textbf{Transfer and Freeze on original errors and originally correct answers.} TextVQA, pooled over eleven models; $n$ counts model-question cases. Gains are in percentage points over Noise for Transfer and over Zero for Freeze, both at $\ell_{\mathrm{sel}}$, with 95\% bootstrap intervals over questions.}
\label{tab:original-error-strata}
\begin{tabular}{lrrrr}
\toprule
& \multicolumn{2}{c}{Original errors (score 0)} & \multicolumn{2}{c}{Originally correct (score 1)} \\
\cmidrule(lr){2-3}\cmidrule(lr){4-5}
Intervention & $n$ & Gain [95\% CI] & $n$ & Gain [95\% CI] \\
\midrule
Transfer & 714 & $+8.28$ [6.11, 10.58] & 2,122 & $+68.73$ [64.93, 72.33] \\
Freeze & 783 & $+2.64$ [0.30, 4.97] & 2,123 & $+49.64$ [45.74, 53.42] \\
\bottomrule
\end{tabular}
\end{table}

Because the Clean run scores zero on the original errors, every correct
answer in this stratum is one that the original run did not produce. On
these questions, Transfer raises accuracy by 8.28~pp, with a gain in each
of the eleven models, and Freeze raises it by 2.64~pp
(Table~\ref{tab:original-error-strata}). It follows that, at $\ell_{\mathrm{sel}}$, the Clean
run already encodes evidence for the correct answer on questions that it
answers incorrectly.

Free generation does not reveal which answers these states can tell apart.
To examine this, we ask LLaVA-OV-1.5-8B, Qwen2.5-VL-7B, and InternVL3-8B to choose
between the reference answer and the distractor of the two-candidate GAS in
Section~\ref{sec:asb-factors}, keeping the original errors whose distractor
shares the answer type of the reference. Because the image precedes the
question and options, causal attention keeps the visual states of this
selection run identical to those of the original open-ended run. We zero
them from $\ell_{\mathrm{sel}}$ onward, leaving the intermediate states below
$\ell_{\mathrm{sel}}$ as the only image evidence. To measure what the image
contributes beyond the question and candidates, we repeat the selection
with the image replaced by a uniform gray image or by the image of another
TextVQA question. Each question is presented with the reference as option A
and as option B, and its score is the lower of the two, which prevents a
preference for one option position from producing a correct score.

\begin{table}[!htbp]
\centering\normalsize
\caption{\textbf{Intermediate states identify the correct answer on original errors.} Original open-ended errors among 300 TextVQA questions. Visual states are zeroed from $\ell_{\mathrm{sel}}$ onward; scores are the lower of the two option orders, in percent, with paired 95\% bootstrap intervals for the differences.}
\label{tab:original-error-selection}
\begin{tabular}{lrrrrr}
\toprule
Model & $n$ & Original & Gray & Original $-$ gray & Original $-$ other image \\
\midrule
LLaVA-OV-1.5-8B & 29 & 74.1 & 52.4 & $+21.7$ [7.2, 37.2] & $+27.2$ [12.4, 43.5] \\
Qwen2.5-VL-7B & 17 & 66.5 & 31.8 & $+34.7$ [14.7, 56.5] & $+36.5$ [17.1, 58.2] \\
InternVL3-8B & 27 & 80.4 & 50.4 & $+30.0$ [14.8, 46.7] & $+22.2$ [9.3, 37.4] \\
\bottomrule
\end{tabular}
\end{table}

In all three models, the original image exceeds both replacements
(Table~\ref{tab:original-error-selection}). Even on the model's own errors,
the visual states computed under the original open-ended prompt thus
distinguish the correct answer from a plausible alternative, consistent
with the Answer Bottleneck: the evidence is encoded, and the error arises
when the decoder determines the answer.
}

\subsection{Verification of proposed answers}

Verification extends the analysis to judging a proposed answer. The prompt asks
whether the proposed answer is correct and requests Yes or No. For the
balanced verification experiment, the proposal is randomly chosen to be
the correct answer or an in-dataset distractor with equal probability.
The prompt is:
\begin{quote}\normalsize\ttfamily
Question: \{question\}\\
Is the answer "\{proposed answer\}"? Reply Yes or No.
\end{quote}
The actual counts can differ slightly from an exact 50/50 split. We
evaluate 300 examples per pair and measure retention on the subset
answered correctly without intervention. Table~\ref{tab:app-verification-floor}
reports its depth, $\ell_{\mathrm{ver}}^{\mathrm{ret}}$, and places the
selection and open-ended depths, $\ell_{\mathrm{sel}}$ and
$\ell_{\mathrm{open}}$, beside it as references. These reference
depths use the full set measurement from Appendix~\ref{app:fixed-target}.

\begin{table}[!htbp]
\centering\normalsize
\caption{\textbf{Balanced yes/no verification.} Each pair uses 300 examples. Verification depth uses retention on its $n_{\mathrm{correct}}$ initially correct examples. Selection and open-ended depths are full set references from the separate comparison with and without the GAS. All depths are layer indices; the different definitions preclude interpreting their difference as a paired format effect.}
\label{tab:app-verification-floor}
\begin{suppwidth}
\begin{tabular}{lrrrrr}
\toprule
\multicolumn{6}{l}{\textbf{TextVQA}} \\
Model & Clean & $n_{\mathrm{correct}}$ & $\ell_{\mathrm{ver}}^{\mathrm{ret}}$ & $\ell_{\mathrm{sel}}$ & $\ell_{\mathrm{open}}$ \\
\midrule
LLaVA-OV-Qwen2-0.5B & 0.543 & 163 & 23 & 13 & 23 \\
LLaVA-OV-Qwen2-7B & 0.923 & 277 & 17 & 15 & 28 \\
LLaVA-OV-1.5-4B & 0.950 & 285 & 18 & 16 & 34 \\
LLaVA-OV-1.5-8B & 0.943 & 283 & 19 & 14 & 34 \\
Qwen2-VL-2B & 0.923 & 277 & 17 & 10 & 23 \\
Qwen2-VL-7B & 0.930 & 279 & 20 & 15 & 27 \\
Qwen2.5-VL-3B & 0.943 & 283 & 22 & 18 & 34 \\
Qwen2.5-VL-7B & 0.900 & 270 & 20 & 15 & 27 \\
InternVL3-1B & 0.893 & 268 & 14 & 12 & 22 \\
InternVL3-8B & 0.887 & 266 & 17 & 17 & 27 \\
InternVL3-14B & 0.913 & 274 & 26 & 22 & 44 \\
\midrule
\multicolumn{6}{l}{\textbf{GQA}} \\
Model & Clean & $n_{\mathrm{correct}}$ & $\ell_{\mathrm{ver}}^{\mathrm{ret}}$ & $\ell_{\mathrm{sel}}$ & $\ell_{\mathrm{open}}$ \\
\midrule
LLaVA-OV-Qwen2-0.5B & 0.610 & 183 & 23 & 13 & 21 \\
LLaVA-OV-Qwen2-7B & 0.823 & 247 & 18 & 15 & 23 \\
LLaVA-OV-1.5-4B & 0.867 & 260 & 19 & 10 & 27 \\
LLaVA-OV-1.5-8B & 0.877 & 263 & 19 & 14 & 25 \\
Qwen2-VL-2B & 0.680 & 204 & 21 & 12 & 23 \\
Qwen2-VL-7B & 0.730 & 219 & 19 & 14 & 25 \\
Qwen2.5-VL-3B & 0.767 & 230 & 32 & 18 & 33 \\
Qwen2.5-VL-7B & 0.800 & 240 & 19 & 16 & 27 \\
InternVL3-1B & 0.753 & 226 & 14 & 7 & 23 \\
InternVL3-8B & 0.803 & 241 & 17 & 17 & 22 \\
InternVL3-14B & 0.877 & 263 & 27 & 26 & 37 \\
\bottomrule
\end{tabular}
\end{suppwidth}
\end{table}

\paragraph{Correct answer and wrong answer controls.}
\label{app:wrong-answer}
To distinguish confirmation from rejection, we separately evaluate prompts
containing only correct proposals or only incorrect proposals. Incorrect proposals use the harder AutoConverter
distractors. The \emph{correct-rejection rate} is the accuracy on the wrong answer
condition; the correct answer condition measures successful confirmation.
Table~\ref{tab:wrong-answer} keeps these conditions separate from balanced
verification.

\begin{table}[!htbp]
\centering\normalsize
\caption{\textbf{Verification with incorrect or correct proposals.} Wrong answer accuracy is the correct-rejection rate; correct answer accuracy is the confirmation rate. These one-class controls are separate from balanced verification. Depths are divided by $L$. --- denotes an unreported condition.}
\label{tab:wrong-answer}
\begin{suppwidth}
\begin{tabular}{lrrrr}
\toprule
\multicolumn{5}{l}{\textbf{TextVQA}} \\
 & \multicolumn{2}{c}{Wrong proposal} & \multicolumn{2}{c}{Correct proposal} \\
\cmidrule(lr){2-3}\cmidrule(lr){4-5}
Model & Accuracy & $\dep/L$ & Accuracy & $\dep/L$ \\
\midrule
LLaVA-OV-Qwen2-0.5B & $0.878$ & $0.96$ & $0.214$ & $0.54$ \\
LLaVA-OV-Qwen2-7B & $0.701$ & $1.00$ & $0.915$ & $0.64$ \\
LLaVA-OV-1.5-4B & $0.827$ & $0.58$ & $0.915$ & $0.50$ \\
LLaVA-OV-1.5-8B & $0.823$ & $0.64$ & $0.929$ & $0.25$ \\
Qwen2-VL-2B & $0.779$ & $0.04$ & $0.884$ & $0.61$ \\
Qwen2-VL-7B & $0.759$ & $0.14$ & $0.932$ & $0.61$ \\
Qwen2.5-VL-3B & $0.789$ & $0.14$ & $0.935$ & $0.61$ \\
Qwen2.5-VL-7B & $0.905$ & $0.07$ & --- & --- \\
InternVL3-1B & $0.677$ & $0.00$ & $0.813$ & $0.58$ \\
InternVL3-8B & $0.850$ & $0.00$ & $0.844$ & $0.61$ \\
InternVL3-14B & $0.847$ & $0.00$ & $0.857$ & $0.58$ \\
\midrule
\multicolumn{5}{l}{\textbf{GQA}} \\
 & \multicolumn{2}{c}{Wrong proposal} & \multicolumn{2}{c}{Correct proposal} \\
\cmidrule(lr){2-3}\cmidrule(lr){4-5}
Model & Accuracy & $\dep/L$ & Accuracy & $\dep/L$ \\
\midrule
LLaVA-OV-Qwen2-0.5B & $0.819$ & $0.29$ & $0.308$ & $0.54$ \\
LLaVA-OV-Qwen2-7B & $0.689$ & $0.11$ & $0.722$ & $0.71$ \\
LLaVA-OV-1.5-4B & $0.672$ & $0.61$ & $0.739$ & $0.56$ \\
LLaVA-OV-1.5-8B & $0.652$ & $0.53$ & --- & --- \\
Qwen2-VL-2B & $0.595$ & $0.00$ & $0.582$ & $0.93$ \\
Qwen2-VL-7B & $0.662$ & $0.00$ & $0.649$ & $0.75$ \\
Qwen2.5-VL-3B & $0.786$ & $0.08$ & $0.562$ & $0.61$ \\
Qwen2.5-VL-7B & --- & --- & $0.589$ & $0.68$ \\
InternVL3-1B & $0.625$ & $0.00$ & $0.595$ & $0.71$ \\
InternVL3-14B & $0.649$ & $0.15$ & $0.739$ & $0.54$ \\
\bottomrule
\end{tabular}
\end{suppwidth}
\end{table}

With hard distractors, correct-rejection accuracy ranges from 0.60 to 0.91.
LLaVA-OV-1.5-8B has normalized wrong answer depths of 0.53--0.64 on the
two tasks. In contrast, Qwen2.5-VL-7B and InternVL3-8B have near-zero
depths on the reported TextVQA controls: their accuracy changes by at most
0.002 under removal. However, a one-class control cannot by itself separate
answer verification from a preference for Yes or No. We therefore
interpret these depths together with balanced verification and the image
interventions.

\subsection{Answer likelihood under the original prompt}
\label{app:asb-one}

To complement the experiments with candidates included in the prompt,
we test whether candidate
likelihoods reveal answer information under the unchanged open-ended
prompt: ``Answer the question using a single word or phrase.'' At each
removal layer, we record greedy answers without candidates in the prompt and
separately score nested candidate sets of sizes $N\in\{2,4,8\}$, each
containing the correct answer and $N-1$ distractors. We score candidates
as continuations of the same image and question prompt. Mean per-token
log-likelihood defines the primary ranking, while summed log-likelihood
checks sensitivity to answer length.

\begin{table}[!htbp]
\centering\normalsize
\setlength{\tabcolsep}{4pt}
\caption{\textbf{Candidate likelihoods under the unchanged open-ended prompt.} Top: first-crossing layer indices for mean per-token and summed log-likelihood. Bottom: ranking accuracy on original open-ended errors using the mean score. Each pair uses 300 examples; candidate sets contain the correct answer.}
\label{tab:asb-one-full}
\begin{tabular}{llrrrrrrrr}
\toprule
& & & & \multicolumn{3}{c}{Mean log-likelihood} & \multicolumn{3}{c}{Summed log-likelihood} \\
\cmidrule(lr){5-7}\cmidrule(lr){8-10}
Model & Task & $L$ & $\ell_{\mathrm{open}}$ & $N{=}2$ & 4 & 8 & $N{=}2$ & 4 & 8 \\
\midrule
LLaVA-OV-1.5-8B & TextVQA & 36 & 34 & 30 & 30 & 32 & 30 & 30 & 32 \\
Qwen2.5-VL-7B & TextVQA & 28 & 27 & 24 & 26 & 26 & 26 & 26 & 27 \\
InternVL3-8B & TextVQA & 28 & 27 & 24 & 24 & 27 & 24 & 24 & 24 \\
LLaVA-OV-1.5-8B & GQA & 36 & 26 & 2 & 10 & 0 & 10 & 24 & 28 \\
Qwen2.5-VL-7B & GQA & 28 & 26 & 20 & 24 & 26 & 14 & 24 & 24 \\
InternVL3-8B & GQA & 28 & 24 & 12 & 22 & 22 & 16 & 20 & 24 \\
\bottomrule
\end{tabular}
\par\vspace{7pt}
\begin{tabular}{llrrrr}
\toprule
Model & Task & Original errors & $N{=}2$ & $N{=}4$ & $N{=}8$ \\
\midrule
LLaVA-OV-1.5-8B & TextVQA & 99 & 0.889 & 0.808 & 0.758 \\
Qwen2.5-VL-7B & TextVQA & 84 & 0.917 & 0.857 & 0.798 \\
InternVL3-8B & TextVQA & 101 & 0.901 & 0.812 & 0.762 \\
LLaVA-OV-1.5-8B & GQA & 110 & 0.873 & 0.755 & 0.555 \\
Qwen2.5-VL-7B & GQA & 118 & 0.932 & 0.822 & 0.720 \\
InternVL3-8B & GQA & 112 & 0.938 & 0.821 & 0.679 \\
\bottomrule
\end{tabular}
\end{table}

\begin{samepage}
At $N=2$, ranking has an earlier first-crossing depth than open-ended
generation in all six model-task pairs for both scoring rules. Moreover, the
ordering $\ell_2\leq\ell_4\leq\ell_8\leq\ell_{\mathrm{open}}$ holds in
five of six pairs for each rule. Importantly, on the original open-ended errors,
two-candidate ranking accuracy is 0.873--0.938 under the primary score.
Ranking remains above uniform chance at $N=4$ and $N=8$ as well.
Because the correct answer is supplied to the ranking procedure, this
analysis tests whether the model assigns useful relative likelihoods;
the inference procedure without supplied correct answers is evaluated
separately in Appendix~\ref{app:goldfree}.
\end{samepage}

\FloatBarrier
{
\subsection{Selection with visual states computed without candidates}
\label{app:candidate-free}

Because the image precedes the question and candidates, causal attention
keeps the visual states identical with or without candidates; supplied
candidates, such as ``5.00'' and ``5.20'' in Figure~\ref{fig:overview},
influence only what later text positions read from these states. This
structure allows us to test whether selection reads evidence that is already present in
visual states computed without candidates.

We use 18 pairs of TextVQA questions that share the question text but have
different images, $A$ and $B$, and different reference answers, $a$ and
$b$. For each image, we record its visual states at $\ell_{\mathrm{sel}}$
under the original open-ended prompt. Every selection run then uses the
same input: a uniform gray image, the shared question, and $a$ and $b$ as
options. As in Transfer, we replace the visual states of this input once
at $\ell_{\mathrm{sel}}$ with those recorded from $A$ or from $B$. Below
$\ell_{\mathrm{sel}}$, the question and candidates meet only the gray
image, and the two runs differ only in the inserted states. In each run,
the preference for $a$ is the logit of its option label minus that of $b$,
averaged over both option orders. The contrast of a pair is half the
difference between this preference with the states of $A$ and with those
of $B$; a positive contrast means that each image's states favor its own
answer.

\begin{table}[!htbp]
\centering\normalsize
\caption{\textbf{Visual states computed without candidates determine the selection.} Eighteen TextVQA image pairs; states recorded under the open-ended prompt are inserted at $\ell_{\mathrm{sel}}$ into the same gray-image selection prompt. Contrast is in logits, with 95\% bootstrap intervals over pairs.}
\label{tab:candidate-free}
\begin{tabular}{lrrr}
\toprule
Model & Pairs & Positive contrast & Mean contrast [95\% CI] \\
\midrule
LLaVA-OV-1.5-8B & 18 & 18 & $+4.94$ [4.37, 5.48] \\
Qwen2.5-VL-7B & 18 & 18 & $+1.57$ [1.28, 1.85] \\
InternVL3-8B & 18 & 17 & $+0.38$ [0.21, 0.54] \\
\bottomrule
\end{tabular}
\end{table}

The inserted states shift the selection toward their own image's answer in
53 of 54 pairs, and the mean contrast is positive in all three models
(Table~\ref{tab:candidate-free}). The evidence that separates the two
candidates is thus encoded before they are supplied; what the GAS changes is
how the decoder uses this evidence to determine the answer.
}

\FloatBarrier
\subsection{Linear probes of text representations}
\label{app:linear-probe}\label{app:linear-probe-full}

The preceding analyses assess the model's own responses and likelihoods.
We additionally test whether proposal correctness is linearly accessible
in text representations. The inputs are balanced yes/no verification
prompts on 300 examples per pair. The feature is the hidden state of
the final prompt token, taken from the output of a specified decoder
layer. Each probe standardizes features within the training fold and fits
an $\ell_2$-regularized logistic regression with $C=1$. Accuracy is averaged
over five stratified folds; held-out examples are not used to fit the
standardization or classifier.

\begin{table}[!htbp]
\centering\normalsize
\caption{\textbf{Linear-probe accuracy at three reference layers.} Parentheses give zero-based decoder-layer output indices. Accuracy is the mean over five held-out folds. Each pair has 300 examples; clean yes/no accuracy is the model\textquotesingle s response accuracy on that probe input set.}
\label{tab:linear-probe-full}
\begin{suppwidth}
\begin{tabular}{lrrrr}
\toprule
\multicolumn{5}{l}{\textbf{TextVQA}} \\
Model & Early & Selection ref. & Later ref. & Clean yes/no \\
\midrule
LLaVA-OV-Qwen2-0.5B & 0.500 (5) & 0.827 (13) & 0.797 (23) & 0.563 \\
LLaVA-OV-Qwen2-7B & 0.753 (5) & 0.943 (15) & 0.953 (27) & 0.927 \\
LLaVA-OV-1.5-4B & 0.783 (5) & 0.970 (16) & 0.973 (35) & 0.910 \\
LLaVA-OV-1.5-8B & 0.777 (5) & 0.927 (14) & 0.973 (34) & 0.930 \\
Qwen2-VL-2B & 0.787 (5) & 0.943 (10) & 0.950 (27) & 0.907 \\
Qwen2-VL-7B & 0.837 (5) & 0.977 (15) & 0.947 (27) & 0.923 \\
Qwen2.5-VL-3B & 0.747 (5) & 0.947 (18) & 0.967 (33) & 0.943 \\
Qwen2.5-VL-7B & 0.863 (5) & 0.980 (15) & 0.977 (27) & 0.913 \\
InternVL3-1B & 0.673 (5) & 0.863 (12) & 0.933 (23) & 0.897 \\
InternVL3-8B & 0.820 (5) & 0.970 (17) & 0.973 (27) & 0.897 \\
InternVL3-14B & 0.653 (5) & 0.943 (22) & 0.967 (46) & 0.893 \\
\midrule
\multicolumn{5}{l}{\textbf{GQA}} \\
Model & Early & Selection ref. & Later ref. & Clean yes/no \\
\midrule
LLaVA-OV-Qwen2-0.5B & 0.617 (5) & 0.813 (13) & 0.843 (18) & 0.620 \\
LLaVA-OV-Qwen2-7B & 0.763 (5) & 0.957 (15) & 0.950 (22) & 0.847 \\
LLaVA-OV-1.5-4B & 0.710 (5) & 0.857 (10) & 0.967 (30) & 0.823 \\
LLaVA-OV-1.5-8B & 0.713 (5) & 0.943 (14) & 0.970 (25) & 0.877 \\
Qwen2-VL-2B & 0.790 (5) & 0.920 (12) & 0.913 (24) & 0.673 \\
Qwen2-VL-7B & 0.743 (5) & 0.940 (14) & 0.957 (23) & 0.667 \\
Qwen2.5-VL-3B & 0.697 (5) & 0.950 (18) & 0.973 (32) & 0.763 \\
Qwen2.5-VL-7B & 0.783 (5) & 0.960 (16) & 0.967 (27) & 0.787 \\
InternVL3-1B & 0.703 (5) & 0.720 (7) & 0.917 (21) & 0.797 \\
InternVL3-8B & 0.803 (5) & 0.957 (17) & 0.973 (22) & 0.813 \\
InternVL3-14B & 0.667 (5) & 0.973 (26) & 0.973 (34) & 0.873 \\
\bottomrule
\end{tabular}
\end{suppwidth}
\end{table}

The early reference is decoder layer 5 for every model. The other two
reference layers are selected using selection and later open-ended depth estimates
available for the probe experiment. Table~\ref{tab:linear-probe-full}
gives the actual layer index beside each accuracy. These are layer
\emph{outputs}, while removal depths elsewhere refer to layer \emph{inputs};
the later probe reference can also differ from the open-ended depth in
the comparison with and without the GAS.

At the selection reference, probe accuracy is 0.720--0.980, with a median
of 0.943. It matches or exceeds clean yes/no accuracy in 19 of 22 pairs.
Moreover, the median gain over layer 5 is 19~pp, while the
median absolute difference from the later reference is below two points.
Thus, proposal correctness is often linearly accessible in intermediate
text representations. This readout establishes accessibility under the
verification prompt, complementing the direct interventions on open-ended
answers provided by Transfer and Freeze.

\FloatBarrier
\section{Candidate set size and answer diversity}
\label{app:answer-space}

\subsection{Candidate set size and output format}
\label{app:asb-two}

To test Conjecture~\ref{conj:answer-space} within selection, the factorial
experiment varies candidate count separately from the required output
format. We evaluate $N\in\{2,4,8\}$ with either an
option-label or answer-text response on LLaVA-OV-1.5-8B, Qwen2.5-VL-7B,
and InternVL3-8B. For each model and task, all six conditions use the
same 300 images, questions, target answers, checkpoint, and evaluated
layers. Candidate sets are nested. At each $N$, both formats present
the same candidates in the same order, and the correct candidate's
position is balanced. This gives 36 conditions across the three models
and two tasks.

For answer-text output, we ignore case and collapse whitespace, then
match the complete response to a candidate. A match to any candidate
counts as format compliance; a match to the correct candidate counts
as a correct answer. Punctuation is preserved. Option-label output is
scored against the correct candidate position.

\begin{table}[!htbp]
\centering\normalsize
\setlength{\tabcolsep}{4pt}
\caption{\textbf{Candidate count and response format: all 36 conditions.} Each condition uses 300 examples. Top: accuracy and answer-text format compliance, as proportions. Bottom: first-crossing and sustained-crossing layer indices. Sustained crossing requires all later evaluated layers to remain within tolerance.}
\label{tab:asb-two-exact}
\begin{tabular}{lllrrrrrr}
\toprule
& & & \multicolumn{3}{c}{Accuracy} & \multicolumn{3}{c}{Format compliance} \\
\cmidrule(lr){4-6}\cmidrule(lr){7-9}
Model & Task & Output & $N{=}2$ & 4 & 8 & $N{=}2$ & 4 & 8 \\
\midrule
LLaVA-OV-1.5-8B & TextVQA & Option label & 0.983 & 0.967 & 0.947 & --- & --- & --- \\
LLaVA-OV-1.5-8B & TextVQA & Answer text & 0.923 & 0.923 & 0.920 & 0.943 & 0.953 & 0.953 \\
Qwen2.5-VL-7B & TextVQA & Option label & 0.977 & 0.957 & 0.953 & --- & --- & --- \\
Qwen2.5-VL-7B & TextVQA & Answer text & 0.907 & 0.913 & 0.917 & 0.920 & 0.930 & 0.940 \\
InternVL3-8B & TextVQA & Option label & 0.980 & 0.963 & 0.950 & --- & --- & --- \\
InternVL3-8B & TextVQA & Answer text & 0.930 & 0.920 & 0.927 & 0.937 & 0.937 & 0.950 \\
LLaVA-OV-1.5-8B & GQA & Option label & 0.940 & 0.923 & 0.877 & --- & --- & --- \\
LLaVA-OV-1.5-8B & GQA & Answer text & 0.827 & 0.907 & 0.870 & 0.837 & 0.957 & 0.963 \\
Qwen2.5-VL-7B & GQA & Option label & 0.957 & 0.910 & 0.887 & --- & --- & --- \\
Qwen2.5-VL-7B & GQA & Answer text & 0.923 & 0.883 & 0.847 & 0.953 & 0.957 & 0.977 \\
InternVL3-8B & GQA & Option label & 0.960 & 0.937 & 0.867 & --- & --- & --- \\
InternVL3-8B & GQA & Answer text & 0.940 & 0.910 & 0.843 & 0.977 & 0.970 & 0.973 \\
\bottomrule
\end{tabular}
\par\vspace{7pt}
\begin{tabular}{lllrrrrrr}
\toprule
& & & \multicolumn{3}{c}{First crossing} & \multicolumn{3}{c}{Sustained crossing} \\
\cmidrule(lr){4-6}\cmidrule(lr){7-9}
Model & Task & Output & $N{=}2$ & 4 & 8 & $N{=}2$ & 4 & 8 \\
\midrule
LLaVA-OV-1.5-8B & TextVQA & Option label & 14 & 16 & 16 & 14 & 16 & 16 \\
LLaVA-OV-1.5-8B & TextVQA & Answer text & 14 & 14 & 16 & 14 & 14 & 16 \\
Qwen2.5-VL-7B & TextVQA & Option label & 16 & 16 & 16 & 16 & 16 & 16 \\
Qwen2.5-VL-7B & TextVQA & Answer text & 16 & 16 & 16 & 16 & 16 & 16 \\
InternVL3-8B & TextVQA & Option label & 16 & 16 & 16 & 16 & 16 & 16 \\
InternVL3-8B & TextVQA & Answer text & 12 & 16 & 16 & 12 & 16 & 16 \\
LLaVA-OV-1.5-8B & GQA & Option label & 0 & 16 & 18 & 6 & 16 & 18 \\
LLaVA-OV-1.5-8B & GQA & Answer text & 4 & 20 & 16 & 22 & 20 & 16 \\
Qwen2.5-VL-7B & GQA & Option label & 16 & 16 & 18 & 16 & 16 & 24 \\
Qwen2.5-VL-7B & GQA & Answer text & 16 & 16 & 16 & 28 & 16 & 16 \\
InternVL3-8B & GQA & Option label & 18 & 18 & 18 & 18 & 18 & 18 \\
InternVL3-8B & GQA & Answer text & 16 & 16 & 18 & 16 & 16 & 18 \\
\bottomrule
\end{tabular}
\end{table}

The first-crossing depth is nondecreasing with candidate count
in 11 of the 12 combinations of model, task, and format. Comparing $N=8$ with
$N=2$, depth increases in seven combinations and is equal in five.
However, dataset-level thresholds can remain equal even when individual
examples change because accuracy is aggregated and only a set of layers is
evaluated. We therefore also report the paired per-example analysis
used in the main text.

For example $i$, candidate count $N$, and output format $o$, the stable depth
$s_i(N,o)$ is the earliest evaluated layer from which the answer remains
correct at every later evaluated layer. A paired comparison includes
examples with observed stable depths under both conditions. We report
the number retained in each comparison, so the resulting mean describes
this paired subset. Confidence intervals use 10,000 bootstrap resamples
of examples with seed 20260813.

\begin{table}[!htbp]
\centering
\normalsize
\setlength{\tabcolsep}{4pt}
\caption{\textbf{Increasing the candidate set from two to eight.} Mean $\Delta_N=[s_i(8,o)-s_i(2,o)]/L$ on examples with both stable depths observed. Positive values indicate later dependence with more candidates. Intervals use 10,000 paired example bootstrap resamples.}
\label{tab:asb-two-nshift}
\begin{tabular}{lllrrc}
\toprule
Model & Task & Output & paired $n$ & mean $\Delta_N$ & 95\% CI \\
\midrule
LLaVA-OV-1.5-8B & TextVQA & Option label & 284 & 0.0812 & [0.0646, 0.0980] \\
LLaVA-OV-1.5-8B & TextVQA & Answer text & 272 & 0.0231 & [0.0010, 0.0451] \\
Qwen2.5-VL-7B & TextVQA & Option label & 284 & 0.1281 & [0.1019, 0.1547] \\
Qwen2.5-VL-7B & TextVQA & Answer text & 271 & 0.0563 & [0.0271, 0.0850] \\
InternVL3-8B & TextVQA & Option label & 284 & 0.1084 & [0.0850, 0.1315] \\
InternVL3-8B & TextVQA & Answer text & 273 & 0.0634 & [0.0406, 0.0862] \\
LLaVA-OV-1.5-8B & GQA & Option label & 256 & 0.0646 & [0.0409, 0.0888] \\
LLaVA-OV-1.5-8B & GQA & Answer text & 227 & 0.0460 & [0.0142, 0.0776] \\
Qwen2.5-VL-7B & GQA & Option label & 265 & 0.1407 & [0.1050, 0.1759] \\
Qwen2.5-VL-7B & GQA & Answer text & 247 & 0.0882 & [0.0564, 0.1209] \\
InternVL3-8B & GQA & Option label & 259 & 0.0718 & [0.0393, 0.1041] \\
InternVL3-8B & GQA & Answer text & 251 & 0.1017 & [0.0731, 0.1319] 
\\
\bottomrule
\end{tabular}
\end{table}

The mean normalized change from two to eight candidates is positive in
all twelve combinations, with all twelve 95\% intervals above zero
(Table~\ref{tab:asb-two-nshift}). The median of these mean changes is
0.0765, with values from 0.0231 to 0.1407. Importantly, increasing candidate
count extends visual dependence under both response formats, supporting
the result on the number of candidates in Section~\ref{sec:asb-factors}.

\begin{table}[!htbp]
\centering
\normalsize
\setlength{\tabcolsep}{4pt}
\caption{\textbf{Changing option-label output to answer-text output.} Mean $\Delta_{\mathrm{form}}=[s_i(N,\mathrm{text})-s_i(N,\mathrm{label})]/L$ on examples with both stable depths observed. Positive values indicate later dependence for answer text. Intervals use 10,000 paired example bootstrap resamples.}
\label{tab:asb-two-form}
\begin{tabular}{llrrrc}
\toprule
Model & Task & $N$ & paired $n$ & mean $\Delta_{\mathrm{form}}$ & 95\% CI \\
\midrule
LLaVA-OV-1.5-8B & TextVQA & 2 & 277 & 0.0556 & [0.0373, 0.0744] \\
LLaVA-OV-1.5-8B & TextVQA & 4 & 276 & -0.0012 & [-0.0193, 0.0167] \\
LLaVA-OV-1.5-8B & TextVQA & 8 & 275 & 0.0024 & [-0.0127, 0.0180] \\
Qwen2.5-VL-7B & TextVQA & 2 & 271 & 0.0818 & [0.0524, 0.1122] \\
Qwen2.5-VL-7B & TextVQA & 4 & 272 & 0.0636 & [0.0364, 0.0918] \\
Qwen2.5-VL-7B & TextVQA & 8 & 274 & 0.0125 & [-0.0136, 0.0391] \\
InternVL3-8B & TextVQA & 2 & 279 & 0.0127 & [-0.0123, 0.0381] \\
InternVL3-8B & TextVQA & 4 & 276 & -0.0060 & [-0.0272, 0.0155] \\
InternVL3-8B & TextVQA & 8 & 276 & -0.0305 & [-0.0497, -0.0114] \\
LLaVA-OV-1.5-8B & GQA & 2 & 238 & 0.0766 & [0.0502, 0.1039] \\
LLaVA-OV-1.5-8B & GQA & 4 & 262 & 0.0683 & [0.0422, 0.0952] \\
LLaVA-OV-1.5-8B & GQA & 8 & 248 & 0.0665 & [0.0426, 0.0923] \\
Qwen2.5-VL-7B & GQA & 2 & 274 & 0.0184 & [-0.0132, 0.0503] \\
Qwen2.5-VL-7B & GQA & 4 & 258 & 0.0159 & [-0.0148, 0.0476] \\
Qwen2.5-VL-7B & GQA & 8 & 244 & -0.0280 & [-0.0590, 0.0035] \\
InternVL3-8B & GQA & 2 & 278 & 0.0117 & [-0.0134, 0.0378] \\
InternVL3-8B & GQA & 4 & 269 & 0.0467 & [0.0198, 0.0755] \\
InternVL3-8B & GQA & 8 & 239 & 0.0254 & [-0.0006, 0.0517] 
\\
\bottomrule
\end{tabular}
\end{table}

By contrast, changing the output format has a smaller and less consistent effect
(Table~\ref{tab:asb-two-form}). Across eighteen comparisons, the mean
changes from label to answer text range from $-0.0305$ to 0.0818,
with a median of 0.0171. Seven intervals are above zero, one is below zero, and ten
include zero. These results identify candidate count as the more
consistent factor within this experiment.

\paragraph{Scoring sensitivity.}
Clean answer-text format compliance ranges from 0.837 to 0.977.
To assess whether the result depends on exact candidate matching,
we also score responses by the open-ended substring matching rule,
which accepts a correct target answer within a longer response.
Under this more permissive rule,
the change from two to eight candidates is positive in all six answer-text
conditions, with a median normalized change of 0.0819 and all intervals
above zero. The median format difference is 0.0124; five intervals
are positive, two negative, and eleven include zero. The qualitative
comparison between candidate count and output format therefore persists.

\paragraph{Dataset-level summary.}
Ordinary least squares on the 36 first-crossing depths gives
\begin{equation}
\bar\ell_{\mathrm{dep}}=0.4158+0.0522\log_2N
-0.0097\mathbf{1}_{\mathrm{text}}
-0.0020\log_2N\,\mathbf{1}_{\mathrm{text}}.
\label{eq:asb-two-regression}
\end{equation}
Here $\mathbf{1}_{\mathrm{text}}$ indicates answer-text output. This is
a descriptive summary; the paired stable-depth comparisons above
provide the main result on the number of candidates.

For the likelihood and factorial tables, thresholds are evaluated from
integer correct answer counts. At $n=300$, a 0.02 drop is exactly six
answers, so the inclusive test is $50(c_{\mathrm{clean}}-c_k)\leq n$.

{
\paragraph{Prompt length and distractor similarity.}
\label{app:length-similarity}
Expanding the GAS adds text as well as alternatives, and the added
alternatives can differ in their similarity to the correct answer. We hold
each factor fixed in turn. The likelihood analysis of
Appendix~\ref{app:asb-one} keeps the original open-ended prompt and scores
each candidate as the answer, which keeps the prompt identical for every
set size. Within its nested sets, we keep the questions whose added distractors
are no more similar to the correct answer than the original distractor,
measured by cosine similarity of all-MiniLM-L6-v2 sentence embeddings. We
then compare each question's stable depth, here the earliest layer from
which zeroing visual states at that or any later tested layer still ranks
the correct answer first, between two and eight candidates.

\begin{table}[!htbp]
\centering\normalsize
\caption{\textbf{Stable depth from two to eight candidates with the original prompt and no closer distractors.} Mean within-question change divided by $L$, on questions whose stable depth is defined for both set sizes, with 95\% bootstrap intervals over questions.}
\label{tab:similarity-controlled}
\begin{tabular}{llrr}
\toprule
Task & Model & Questions & Change [95\% CI] \\
\midrule
TextVQA & LLaVA-OV-1.5-8B & 44 & $+0.21$ [0.13, 0.30] \\
TextVQA & Qwen2.5-VL-7B & 44 & $+0.26$ [0.16, 0.36] \\
TextVQA & InternVL3-8B & 44 & $+0.20$ [0.12, 0.29] \\
GQA & LLaVA-OV-1.5-8B & 24 & $+0.11$ [0.03, 0.21] \\
GQA & Qwen2.5-VL-7B & 37 & $+0.12$ [0.06, 0.20] \\
GQA & InternVL3-8B & 36 & $+0.11$ [0.05, 0.19] \\
\bottomrule
\end{tabular}
\end{table}

The stable depth increases by 0.11--0.26 of model depth in all six pairs
(Table~\ref{tab:similarity-controlled}): additional alternatives extend
visual dependence even when the prompt is unchanged and no distractor is
closer to the correct answer. When the candidates are listed for selection, we instead pad
the two-candidate prompt to the exact input token length of the
eight-candidate prompt, inserting the line ``Padding (ignore):'' followed
by repetitions of either ``note'' or ``item'' before the final
instruction. Padding leaves the sustained-crossing depth of the
two-candidate prompt unchanged in five of six model-task pairs and shifts
it by two layers in the sixth.
}

\FloatBarrier
\subsection{Answer entropy and the included model-task pairs}
\label{app:validity}

The cross-benchmark analysis complements the intervention on the number of candidates
with a descriptive measure of answer diversity. For answer frequencies $p(z)$,
$H=-\sum_z p(z)\log_2p(z)$ is measured in bits. Specifically, a higher value means
that the distribution covers more answers or is less concentrated.
The answer corpora used to estimate these values are larger than the
124--300-example intervention sets. Their sizes and entropy values are
listed in Table~\ref{tab:entropy-sources}.

\begin{table}[!htbp]
\centering\normalsize
\caption{\textbf{Answer distribution summaries used for entropy.} Counts refer to the answer corpus used for each task. BLINK uses a uniform two-label reference.}
\label{tab:entropy-sources}
\begin{suppwidth}
\begin{tabular}{lrrrl}
\toprule
Task & Answers & Unique & $H$ (bits) & Basis \\
\midrule
POPE & 3,000 & 2 & 1.0000 & Answer frequencies \\
BLINK-spatial & --- & 2 & 1.0000 & Uniform reference \\
BLINK-depth & --- & 2 & 1.0000 & Uniform reference \\
MMBench & 4,329 & 4 & 1.9960 & Answer frequencies \\
ScienceQA & 4,241 & 5 & 1.7214 & Answer frequencies \\
GQA & 12,578 & 722 & 6.5363 & Answer frequencies \\
TextVQA & 8,652 & 6,049 & 11.7746 & Answer frequencies \\
DocVQA & 2,674 & 2,272 & 10.9662 & Answer frequencies \\
\bottomrule
\end{tabular}
\end{suppwidth}
\end{table}

GQA uses the benchmark's balanced test-development answer corpus.
TextVQA uses five training shards, totaling 8,652 answers; the DocVQA
corpus contains 2,674 answers. TextVQA and DocVQA
use the most frequent annotated answer per example, lowercased with
surrounding whitespace removed. For the fixed-choice MMBench and ScienceQA
tasks, we instead use validation
answer label frequencies. The binary reference uses $H=1$: BLINK is
assigned a uniform two-label distribution, while POPE's balanced yes/no
distribution has the same entropy. These choices summarize answer
diversity at the task level, separately from the sample used to measure
dependency depth.

\paragraph{Inclusion rules.}
Two of the 88 benchmark pairs have clean accuracy below 0.20 and are
excluded from all pooled regressions, leaving 86. For the main
visualization and regression across the eight task means, the additional rule is
$A^{\mathrm{clean}}-2^{-H}\geq0.10$, leaving 81 pairs. Here $2^{-H}$
is an entropy-based reference value. It equals uniform chance for a
balanced fixed-choice task; for a nonuniform or open-ended answer
distribution it is a screening reference, not the accuracy of a
particular guessing model. The 81-pair analysis includes two
combinations with $\dep=L$.

A sensitivity analysis restricts the 86-pair set to the 84 combinations
with $\dep<L$. The image-dependence analysis
below uses weights on all 86 pairs; restricting it to pairs with $w=1$
leaves 73. Each analysis reports its corresponding set of pairs.

\paragraph{Image-dependence weighting.}
We compare clean accuracy with a no-image control $A^B$. These
controls include both randomized projected visual features and replaced
input images, with benchmark-specific prompts and answer matching.
The image intervention is therefore not uniform across this analysis.
It is distinct from the
Gaussian-image controls on the same examples in Appendix~\ref{app:fixed-target}.
The weight is
\begin{equation}
w=\operatorname{clip}\left(
\frac{A^{\mathrm{clean}}-A^B-0.05}{0.10},0,1\right).
\label{eq:validity-weight}
\end{equation}
The thresholds 0.05 and 0.15 define a gradual weighting rule.
There are 73 pairs with $w=1$, eleven
with $0<w<1$, and two with $w=0$. The zero-weight pairs are
LLaVA-OV-Qwen2-0.5B and Qwen2.5-VL-3B on BLINK-depth, whose clean
accuracies are near the binary reference and show no advantage over
their no-image controls. Weighted least squares minimizes
$\sum_j w_j(\bar\ell_j-\hat\ell_j)^2$.

The main task mean fit has $R^2=0.936$. The 86-pair unweighted fit gives
$R^2=0.693$; with image-dependence weighting, this rises to $R^2=0.815$; restricting
to the 73 pairs with $w=1$ gives $R^2=0.865$. Thus the association
persists under these different inclusion rules. Its interpretation
remains descriptive because the benchmarks differ in visual content
as well as answer requirements.

\subsection{Alternative predictors}

\begin{table}[!htbp]
\centering\normalsize
\caption{\textbf{Alternative predictors on the same 86 pairs.} Unweighted ordinary least squares gives $R^2$ for each predictor alone, with answer entropy $H$, and the increment over $H$ alone.}
\label{tab:alternative-predictors}
\begin{suppwidth}
\begin{tabular}{lrrr}
\toprule
Predictor & $R^2$ alone & With $H$ & Increment \\
\midrule
Answer entropy $H$ & 0.693 & --- & --- \\
No-image accuracy & 0.520 & 0.693 & +0.000 \\
$\log$(parameters) & 0.045 & 0.723 & +0.029 \\
Hidden size & 0.031 & 0.713 & +0.020 \\
Model family (five families) & 0.014 & 0.701 & +0.008 \\
Clean accuracy & 0.000 & 0.709 & +0.015 \\
Model depth $L$ & 0.000 & 0.694 & +0.001 \\
\bottomrule
\end{tabular}
\end{suppwidth}
\end{table}

To contextualize the entropy association, Table~\ref{tab:alternative-predictors}
compares entropy with no-image
accuracy, model size, hidden size, family, clean accuracy, and decoder
depth on the same 86 pairs. Model family uses five categories, matching
the model list in Appendix~\ref{app:measurement}. No-image accuracy is
strongly correlated with entropy, and adding it to entropy changes
$R^2$ by less than 0.001.

\paragraph{Answer length.}
Answer diversity and response length describe different properties of a
task. We therefore compare entropy with the logarithm of mean answer length,
measured in whitespace-separated words in the ground-truth answers. The task means
are 1.00 for POPE, both BLINK tasks, and ScienceQA; 1.80 for MMBench;
1.06 for GQA; 1.39 for TextVQA; and 2.42 for DocVQA. This analysis uses
the 84 combinations with $\dep<L$. Without weighting, length alone
has $R^2=0.226$, entropy has 0.677, and their joint fit has 0.677.
With the weights in Eq.~(\ref{eq:validity-weight}), the corresponding
values are 0.210, 0.804, and 0.807. Importantly, adding entropy to length
increases the weighted $R^2$ by 0.597, whereas adding length to entropy increases it
by 0.003. Thus mean answer length explains little additional variation
once entropy is included at the task level.

\subsection{Robustness of the entropy regression}
\label{app:entropy-robustness}

The eight task means used in the main text satisfy the descriptive fit
\begin{equation}
\bar\ell_{\mathrm{dep}}=0.038H+0.522,
\qquad R^2=0.936,\quad n_{\mathrm{tasks}}=8.
\label{eq:entropy}
\end{equation}
Because entropy has one value per task, this regression has eight distinct
task-level observations. To assess robustness at that level,
Table~\ref{tab:entropy-robustness} uses the alternative 84-pair set
with $\dep<L$. It reports a task mean fit, pooled fits after
leaving out one task at a time, and a bootstrap that resamples whole tasks.

\begin{table}[!htbp]
\centering
\normalsize
\setlength{\tabcolsep}{4pt}
\caption{\textbf{Entropy regression for the 84 combinations with $\dep<L$.} The task mean fit uses eight means. Leave-one-task-out fits use the remaining model-task pairs; cluster-bootstrap intervals use 5,000 resamples of whole tasks. These are sensitivity analyses with a different inclusion rule from the main 81-pair task mean fit.}
\label{tab:entropy-robustness}
\begin{tabular}{lccc}
\toprule
Analysis & slope & $R^2$ & note \\
\midrule
Pooled settings ($n{=}84$)        & $0.043$ & $0.68$ & 8 tasks \\
Task mean ($n{=}8$)            & $0.043$ & $0.94$ & 8 task means \\
Leave-one-task-out            & $0.041$ to $0.045$ & n/a & TextVQA most influential \\
Task cluster bootstrap        & $[0.037,0.058]$ & $[0.23,0.90]$ & resamples tasks \\
\bottomrule
\end{tabular}
\end{table}

Importantly, all leave-one-task-out slopes are positive. On these 84 pairs, entropy
alone gives $R^2=0.68$, no-image accuracy gives 0.50, and their joint fit
gives 0.68. The two predictors are correlated ($r=-0.86$), so the joint
fit should be interpreted with that overlap in mind.

Within fixed-choice tasks, the association is weak ($R^2=0.004$, slope
0.021, three distinct entropy values). By contrast, within the three open-ended
tasks, the pooled association is stronger ($R^2=0.73$, slope 0.027),
with three task-level entropy values. These results support entropy as
a summary of broad benchmark differences. Alongside this descriptive
association, the experiments on the same examples and on the number of candidates provide
controlled evidence for the effect of the GAS.

\FloatBarrier
\section{Error recovery and practical implications}
\label{app:recovery}

\subsection{Two-stage inference with the model-generated GAS}
\label{app:goldfree}

To evaluate two-stage inference with the GAS under practical conditions, we
construct candidate pools without ground-truth answers. LLaVA-OV-1.5-8B,
Qwen2.5-VL-7B, and InternVL3-8B each serve as the target model on the
same 300 TextVQA and 300 GQA examples. Each model first generates one
greedy answer and seven sampled answers under the original open-ended
prompt. Sampling uses temperature 0.7, top-$p$ 0.9, and a maximum of
16 new tokens.

For each target, the primary pool takes \rev{the greedy answer from each
of the other two models.} The comparison takes eight answers from the
target itself\rev{, its greedy answer and seven sampled answers.
Table~\ref{tab:goldfree-budget} also reports pools with four or eight
answers from each other model, taken in generation order.} Ground-truth
answers are used only for evaluation, after generation, pool construction,
ordering, and selection.

Candidates are deduplicated after case folding and whitespace normalization.
We alternate between the two source models and keep at most eight distinct
answers. An answer generated by another model is retained even when its
text matches the target's original answer; the target's original answer
is not separately added to the primary pool.

For selection, candidates are shuffled deterministically for presentation.
Each candidate is assigned an option label (A, B, and so on). Direct
selection compares the model's next-token logits for these labels and
returns the candidate associated with the highest-scoring label.
A single candidate is returned directly;
an empty pool falls back to the original answer. No primary pool is empty.
\rev{Original, generated, and selected answers are scored with the benchmark
metrics of Appendix~\ref{app:models}.}

\paragraph{Metrics and full results.}
\emph{Coverage} is the fraction of original errors for which the pool contains
a correct answer. \emph{Recovery} is the fraction of original errors corrected
by the complete procedure. \emph{Reverse errors} are originally correct answers
made incorrect. \rev{Net accuracy gain is the change in mean score over all
predictions.} The recovery denominator is \rev{442} original errors, while
accuracy uses all 1,800 predictions.

\begin{table}[!htbp]
\centering\normalsize
\setlength{\tabcolsep}{4pt}
\caption{\textbf{Model-generated candidate selection on six model-task pairs.} Each pair uses 300 examples. Top: original errors, recovery with a supplied correct candidate, and model-generated candidate coverage and recovery. Bottom: selection accuracy with candidates from other models and reverse errors. Rates are percentages; pools are constructed without ground truth.}
\label{tab:goldfree-main}

\begin{tabular}{llrrrrr}
\toprule
Task & Target model & Errors & Supplied & Coverage & Other recovery & Own recovery \\
\midrule
TextVQA & LLaVA-OV-1.5-8B & 37 & 100.0 & 78.4 & 67.6 & 18.9 \\
TextVQA & Qwen2.5-VL-7B & 25 & 96.0 & 68.0 & 48.0 & 20.0 \\
TextVQA & InternVL3-8B & 34 & 97.1 & 76.5 & 73.5 & 17.6 \\
GQA & LLaVA-OV-1.5-8B & 112 & 85.7 & 37.5 & 21.4 & 13.4 \\
GQA & Qwen2.5-VL-7B & 120 & 89.2 & 41.7 & 25.0 & 10.8 \\
GQA & InternVL3-8B & 114 & 91.2 & 38.6 & 26.3 & 8.8 \\
\textbf{Pooled} & --- & 442 & 90.7 & 47.1 & 33.0 & 12.7 \\
\bottomrule
\end{tabular}
\par\vspace{7pt}
\begin{tabular}{llrrr}
\toprule
Task & Target model & Original accuracy & Reverse errors & Final accuracy \\
\midrule
TextVQA & LLaVA-OV-1.5-8B & 83.2 & 9 & 89.3 \\
TextVQA & Qwen2.5-VL-7B & 87.9 & 17 & 86.4 \\
TextVQA & InternVL3-8B & 85.3 & 12 & 89.0 \\
GQA & LLaVA-OV-1.5-8B & 62.7 & 17 & 65.0 \\
GQA & Qwen2.5-VL-7B & 60.0 & 19 & 63.7 \\
GQA & InternVL3-8B & 62.0 & 28 & 62.7 \\
\textbf{Pooled} & --- & 73.5 & 102 & 76.0 \\
\bottomrule
\end{tabular}
\end{table}

The primary procedure recovers \rev{146} errors and introduces \rev{102}
reverse errors. Accuracy therefore rises from \rev{73.52\% to 76.01\%, a
gain of 2.49~pp}. By comparison, candidates from the target model recover
\rev{56} errors and introduce \rev{82} reverse errors. Moreover, recovery
with candidates from other models exceeds recovery with candidates from the
same model in all six pairs; final accuracy improves over original
generation in \rev{five of the six pairs}.

The 95\% intervals use 10,000 bootstrap resamples with seed \rev{20261111}.
Within each task, we resample its 300 examples and keep the three target
models' predictions for an example together. This accounts for shared
questions across models. The recovery interval is \rev{$[28.0,38.6]\%$},
and the net gain interval is \rev{$[1.37,3.62]$}~pp. Compared with candidates
from the same model, recovery increases by \rev{20.4} points
(\rev{$[15.6,25.6]$}), and final accuracy by \rev{4.08} points
(\rev{$[2.57,5.61]$}).

\paragraph{Candidate count and selection method.}
\begin{table}[!htbp]
\centering\normalsize
\setlength{\tabcolsep}{4pt}
\caption{\textbf{Candidate generation budget.} \rev{Coverage, recovery, reverse errors, and net gain use} direct selection\rev{; the last column applies frequency voting to the same pools}. Coverage and recovery are percentages of the same \rev{442} original errors; net gains use all 1,800 predictions. The cap of eight distinct candidates is applied after deduplication.}
\label{tab:goldfree-budget}
\begin{suppwidth}

\begin{tabular}{lrrrrrrr}
\toprule
Candidate source & \shortstack{Raw\\answers} & \shortstack{Distinct answers\\(mean)} & Coverage & Recovery & Reverse & \shortstack{Net gain\\(pp)} & \shortstack{Voting gain\\(pp)} \\
\midrule
Other models, 1 answer each & 2 & 1.28 & 47.1 & 33.0 & 102 & +2.49 & $-0.24$ \\
Other models, 4 answers each & 8 & 1.73 & 56.1 & 27.6 & 113 & +0.68 & +1.25 \\
Other models, 8 answers each & 16 & 2.00 & 60.4 & 26.0 & 124 & $-0.72$ & +2.44 \\
Target model, 8 answers & 8 & 1.52 & 32.8 & 12.7 & 82 & $-1.59$ & $-0.05$ \\
\bottomrule
\end{tabular}
\end{suppwidth}
\end{table}

Using one, four, or eight answers from each other model gives two, eight,
or sixteen raw generations before deduplication; the distinct answer
cap remains eight. Although coverage increases with this budget,
\rev{recovery by direct selection decreases from 33.0\% to 26.0\%, whereas
frequency voting benefits from the repeated answers in larger pools}
(Table~\ref{tab:goldfree-budget}). Thus, additional correct
candidates do not automatically translate into greater recovery\rev{; larger
pools also contain more alternatives for the target to distinguish
(Section~\ref{sec:asb-factors}). Majority voting over the target's own
eight answers, as in self-consistency \citep{wang2023selfconsistency},
leaves accuracy unchanged ($-0.05$~pp, $[-0.48,0.37]$).} We
therefore compare selection methods on identical pools to examine the
contribution of selection while holding candidate generation fixed.

On the primary pool, we compare direct selection with frequency voting,
mean per-token candidate likelihood under the original prompt, and
answer-text generation with candidates in the prompt
(Table~\ref{tab:goldfree-readout}). Recovery rates and counts of reverse errors
are \rev{33.3\% and 148} for frequency voting, \rev{36.4\% and 106} for likelihood,
\rev{28.5\% and 102} for answer-text generation, and \rev{33.0\% and 102} for direct
selection. The generated answer matches a candidate in \rev{95.1\%} of cases.

After deduplication, \rev{1,296} of 1,800 primary pools (\rev{72.0\%}) contain one
answer. Consequently, the target chooses among alternatives in the remaining
\rev{504} predictions. Of the \rev{146} recovered errors, \rev{53 (36.3\%)} come from
these multiple-candidate cases. Crucially, direct selection improves accuracy over
frequency voting by \rev{2.73} points overall \rev{($[1.29,4.23]$)} and \rev{9.76} points on those \rev{504}
predictions. These comparisons establish the complementary contributions
of candidate generation and selection: other models supply useful answers,
and the selection procedure affects accuracy when alternatives remain.

\paragraph{Visual input during selection.}
To measure the image contribution after candidate generation, we reuse
the \rev{pools with four answers from each other model} and hold the question, candidate
order, labels, and selection prompt fixed. Only the selector's image is
replaced, using either a uniform gray image with RGB values $(128,128,128)$
or an image from another example in the same task. Replacement images
have the original dimensions. Donor images are sampled with seed 20260926
after excluding images with identical pixels. The 973 single-candidate
cases return the same answer in all conditions.
Accuracy across
all 1,800 predictions is \rev{74.19\%} with the original image, \rev{70.68\%} with
the gray image, and \rev{70.02\%} with another example's image. The original
image therefore contributes to selection accuracy even after the
candidate answers have been generated.

\paragraph{Including the target's original answer.}
\begin{table}[!htbp]
\centering\normalsize
\setlength{\tabcolsep}{4pt}
\caption{\textbf{Including the target model\textquotesingle s original answer.} All rows use 300 examples per task and target. Recovery is a percentage of original errors; reverse errors are counts; net gain uses all 1,800 predictions.}
\label{tab:goldfree-own}
\begin{suppwidth}

\begin{tabular}{lrrrr}
\toprule
Candidate source & Predictions & Recovery & Reverse & Net gain (pp) \\
\midrule
Other models, 1 answer each & 1800 & 33.0 & 102 & +2.49 \\
Other models, 1 answer each + target answer & 1800 & 20.4 & 67 & +1.47 \\
Other models, 4 answers each & 1800 & 27.6 & 113 & +0.68 \\
Other models, 4 answers each + target answer & 1800 & 20.1 & 95 & $-0.16$ \\
\bottomrule
\end{tabular}
\end{suppwidth}
\end{table}

Retaining the target's original answer introduces a tradeoff. Adding it to
the pool reduces both recovery and reverse errors in the 300-example
evaluations (Table~\ref{tab:goldfree-own}): it preserves some original
successes but also makes some original failures harder to correct.

\paragraph{Additional ablations on smaller subsets.}
\begin{table}[!htbp]
\centering\normalsize
\setlength{\tabcolsep}{4pt}
\caption{\textbf{Additional ablations on 100 examples per task and target.} Recovery is a percentage of each row\textquotesingle s original errors; net gain uses all predictions in that row. Single-source rows evaluate different target-model sets, as specified below.}
\label{tab:goldfree-dev}
\begin{suppwidth}

\begin{tabular}{llrrrr}
\toprule
Candidate source & Method & Predictions & Recovery & Reverse & Net gain (pp) \\
\midrule
\multicolumn{6}{l}{\emph{Candidate retention}} \\
Other models, 4 each, retain matches & Answer text & 600 & 28.3 & 35 & +0.80 \\
Other models, 4 each, exclude matches & Answer text & 600 & 37.2 & 62 & $-1.73$ \\
Other models, 8 each, retain matches & Answer text & 600 & 27.6 & 37 & +0.05 \\
Other models, 8 each, exclude matches & Answer text & 600 & 38.6 & 71 & $-3.18$ \\
\midrule\multicolumn{6}{l}{\emph{Candidate source}} \\
Only LLaVA-OV-1.5-8B & Direct & 400 & 31.6 & 30 & $-1.37$ \\
Only Qwen2.5-VL-7B & Direct & 400 & 38.6 & 26 & +3.43 \\
Only InternVL3-8B & Direct & 400 & 29.8 & 32 & $-0.43$ \\
\midrule\multicolumn{6}{l}{\emph{Selection prompt}} \\
Other models, 1 answer each & Direct & 600 & 37.2 & 32 & +3.85 \\
Other models, 1 answer each & Reconsider & 600 & 38.6 & 31 & +4.22 \\
Other models, 4 answers each & Direct & 600 & 34.5 & 30 & +3.70 \\
Other models, 4 answers each & Reconsider & 600 & 37.9 & 36 & +3.15 \\
\bottomrule
\end{tabular}
\end{suppwidth}
\end{table}

These ablations use 100 examples per task and target, separately from
the 300-example primary evaluation. First, excluding answers from other models that
match the target's greedy answer increases recovery but reduces net
accuracy because some removed answers are correct. Second, a single source is
evaluated on the other two targets, giving 400 predictions per source;
comparisons with two sources have 600. Their aggregate accuracies therefore compare different target sets as well
as different sources. Finally, asking the
model to reconsider has no consistent advantage over direct selection.

\clearpage
\subsection{Recovery when the correct answer is supplied}

To place the model-generated candidate results in context, the diagnostic with a supplied correct candidate
measures recovery when a correct candidate is guaranteed.
It compares open-ended answering with two-choice selection on the same image
and question, including the correct answer among the choices. This
diagnostic quantifies the opportunity that practical candidate generation
and selection seek to realize.

Let $c_i^I\in\{0,1\}$ indicate a correct answer under setting $I$.
The selection recovery rate is
\begin{equation}
\mathrm{SR}=\frac{\sum_i\mathbf{1}[c_i^{\mathrm{open}}=0\wedge
c_i^{\mathrm{sel}}=1]}{\sum_i\mathbf{1}[c_i^{\mathrm{open}}=0]}.
\label{eq:sr}
\end{equation}
The evaluation across the six pairs in the main text corrects \rev{401 of 442}
errors, or \rev{90.7\%}. To assess the breadth of this result, the extended experiment
below uses 1,000 examples per pair across eleven models and three tasks,
with its own error sets.

\begin{figure}[H]
\centering
\includegraphics[width=\textwidth]{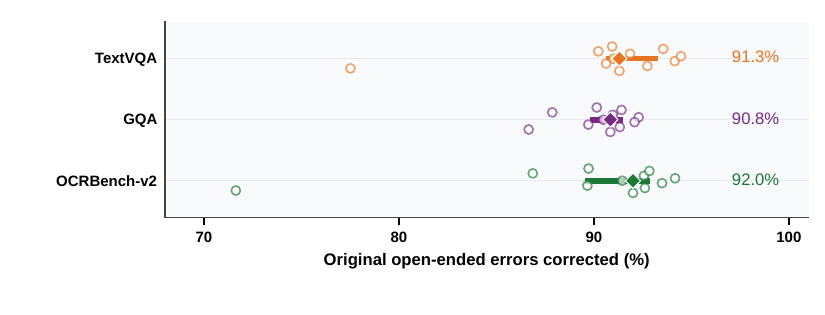}
\caption{\textbf{Error recovery with a correct candidate.}
Recovery among original open-ended errors for eleven models per task
(1,000 examples per model). Diamonds and intervals summarize the model
results as task medians and interquartile ranges.}
\label{fig:app-oracle-recovery}\label{fig:cic-wrap}
\end{figure}

\begin{table}[!htbp]
\centering\normalsize
\setlength{\tabcolsep}{4pt}
\caption{\textbf{Recovery with a supplied correct candidate: full results.} Each pair uses the same 1,000 examples in both answering settings. Noise-image accuracy uses the open-ended prompt. Recovery is the fraction of original open-ended errors corrected by two-choice selection (Eq.~(\ref{eq:sr})). All values are proportions.}
\label{tab:cic}
\begin{tabular}{lrrrr}
\toprule
\multicolumn{5}{c}{\textbf{TextVQA}} \\
\midrule
Model & Open-ended & Two-choice & Noise image & Recovery \\
\midrule
LLaVA-OV-Qwen2-0.5B & 0.38 & 0.84 & 0.03 & 0.78 \\
LLaVA-OV-Qwen2-7B & 0.57 & 0.98 & 0.04 & 0.94 \\
LLaVA-OV-1.5-4B & 0.65 & 0.97 & 0.05 & 0.91 \\
LLaVA-OV-1.5-8B & 0.65 & 0.97 & 0.06 & 0.91 \\
Qwen2-VL-2B & 0.64 & 0.97 & 0.04 & 0.92 \\
Qwen2-VL-7B & 0.68 & 0.97 & 0.04 & 0.90 \\
Qwen2.5-VL-3B & 0.66 & 0.98 & 0.05 & 0.94 \\
Qwen2.5-VL-7B & 0.69 & 0.98 & 0.07 & 0.94 \\
InternVL3-1B & 0.53 & 0.95 & 0.05 & 0.91 \\
InternVL3-8B & 0.59 & 0.97 & 0.05 & 0.93 \\
InternVL3-14B & 0.59 & 0.96 & 0.07 & 0.91 \\
\textbf{Median} & \textbf{0.64} & \textbf{0.97} & \textbf{0.05} & \textbf{0.91} \\
\bottomrule
\end{tabular}
\par\vspace{7pt}
\begin{tabular}{lrrrr}
\toprule
\multicolumn{5}{c}{\textbf{GQA}} \\
\midrule
Model & Open-ended & Two-choice & Noise image & Recovery \\
\midrule
LLaVA-OV-Qwen2-0.5B & 0.50 & 0.90 & 0.27 & 0.87 \\
LLaVA-OV-Qwen2-7B & 0.62 & 0.96 & 0.31 & 0.92 \\
LLaVA-OV-1.5-4B & 0.62 & 0.95 & 0.32 & 0.90 \\
LLaVA-OV-1.5-8B & 0.64 & 0.96 & 0.31 & 0.91 \\
Qwen2-VL-2B & 0.60 & 0.95 & 0.30 & 0.90 \\
Qwen2-VL-7B & 0.62 & 0.96 & 0.32 & 0.91 \\
Qwen2.5-VL-3B & 0.61 & 0.96 & 0.33 & 0.92 \\
Qwen2.5-VL-7B & 0.61 & 0.94 & 0.38 & 0.88 \\
InternVL3-1B & 0.56 & 0.94 & 0.29 & 0.90 \\
InternVL3-8B & 0.62 & 0.96 & 0.31 & 0.91 \\
InternVL3-14B & 0.64 & 0.96 & 0.34 & 0.91 \\
\textbf{Median} & \textbf{0.62} & \textbf{0.96} & \textbf{0.31} & \textbf{0.91} \\
\bottomrule
\end{tabular}
\par\vspace{7pt}
\begin{tabular}{lrrrr}
\toprule
\multicolumn{5}{c}{\textbf{OCRBench-v2}} \\
\midrule
Model & Open-ended & Two-choice & Noise image & Recovery \\
\midrule
LLaVA-OV-Qwen2-0.5B & 0.21 & 0.75 & 0.07 & 0.72 \\
LLaVA-OV-Qwen2-7B & 0.39 & 0.95 & 0.12 & 0.93 \\
LLaVA-OV-1.5-4B & 0.50 & 0.95 & 0.15 & 0.92 \\
LLaVA-OV-1.5-8B & 0.50 & 0.94 & 0.15 & 0.90 \\
Qwen2-VL-2B & 0.45 & 0.96 & 0.11 & 0.93 \\
Qwen2-VL-7B & 0.50 & 0.96 & 0.15 & 0.94 \\
Qwen2.5-VL-3B & 0.49 & 0.93 & 0.15 & 0.90 \\
Qwen2.5-VL-7B & 0.54 & 0.96 & 0.16 & 0.93 \\
InternVL3-1B & 0.35 & 0.90 & 0.10 & 0.87 \\
InternVL3-8B & 0.46 & 0.94 & 0.14 & 0.93 \\
InternVL3-14B & 0.46 & 0.95 & 0.17 & 0.91 \\
\textbf{Median} & \textbf{0.46} & \textbf{0.95} & \textbf{0.15} & \textbf{0.92} \\
\bottomrule
\end{tabular}
\end{table}

Across this larger evaluation, median recovery is 0.91 on TextVQA, 0.91 on GQA, and 0.92 on
OCRBench-v2 (Figure~\ref{fig:app-oracle-recovery}; Table~\ref{tab:cic}). The noise-image column reports
open-ended accuracy. The image control on the same selection examples appears in
Table~\ref{tab:ab-image-control}.

\FloatBarrier
\subsection{Recovery with candidates included in both prompts}
\label{app:output-form-recovery}

To examine output requirements when candidates are already provided,
we compare answer-text and option-label responses with both candidate
answers included in the prompt. Each condition uses 300 examples per pair. The comparison changes
candidate presentation and the required response, so it measures their
combined effect. Recovery uses errors from the answer-text condition
with candidates in the prompt.

\begin{table}[!htbp]
\centering\normalsize
\setlength{\tabcolsep}{4pt}
\caption{\textbf{Recovery with candidates included in both prompts.} Each pair uses 300 examples. Corrected and new errors count the two directions between answer-text and label outputs. Recovery uses answer-text errors, with 95\% Wilson intervals. Noise is answer-text accuracy with a noise image; all rates are proportions.}
\label{tab:app-cic-output-form}
\begin{suppwidth}
\begin{tabular}{lrrrrcr}
\toprule
\multicolumn{7}{c}{\textbf{TextVQA}} \\
\midrule
Model & Answer text & Label & Corrected & New errors & Recovery [95\% CI] & Noise \\
\midrule
LLaVA-OV-Qwen2-0.5B & $0.397$ & $0.823$ & $140$ & $12$ & $0.773$ {\normalsize[$0.707$,$0.828$]} & $0.233$ \\
LLaVA-OV-Qwen2-7B & $0.817$ & $0.987$ & $53$ & $2$ & $0.964$ {\normalsize[$0.877$,$0.990$]} & $0.453$ \\
LLaVA-OV-1.5-4B & $0.843$ & $0.983$ & $44$ & $2$ & $0.936$ {\normalsize[$0.828$,$0.978$]} & $0.490$ \\
LLaVA-OV-1.5-8B & $0.897$ & $0.973$ & $23$ & $0$ & $0.742$ {\normalsize[$0.568$,$0.863$]} & $0.733$ \\
Qwen2-VL-2B & $0.873$ & $0.980$ & $35$ & $3$ & $0.921$ {\normalsize[$0.792$,$0.973$]} & $0.540$ \\
Qwen2-VL-7B & $0.837$ & $0.983$ & $44$ & $0$ & $0.898$ {\normalsize[$0.782$,$0.956$]} & $0.587$ \\
Qwen2.5-VL-3B & $0.827$ & $0.977$ & $46$ & $1$ & $0.885$ {\normalsize[$0.770$,$0.946$]} & $0.717$ \\
Qwen2.5-VL-7B & $0.717$ & $0.983$ & $80$ & $0$ & $0.941$ {\normalsize[$0.870$,$0.975$]} & $0.547$ \\
InternVL3-1B & $0.843$ & $0.947$ & $35$ & $4$ & $0.745$ {\normalsize[$0.605$,$0.848$]} & $0.653$ \\
InternVL3-8B & $0.820$ & $0.973$ & $50$ & $4$ & $0.926$ {\normalsize[$0.825$,$0.971$]} & $0.577$ \\
InternVL3-14B & $0.950$ & $0.970$ & $9$ & $3$ & $0.600$ {\normalsize[$0.357$,$0.802$]} & $0.807$ \\
\bottomrule
\end{tabular}
\end{suppwidth}
\par\vspace{7pt}
\begin{suppwidth}
\begin{tabular}{lrrrrcr}
\toprule
\multicolumn{7}{c}{\textbf{GQA}} \\
\midrule
Model & Answer text & Label & Corrected & New errors & Recovery [95\% CI] & Noise \\
\midrule
LLaVA-OV-Qwen2-0.5B & $0.570$ & $0.917$ & $111$ & $7$ & $0.861$ {\normalsize[$0.790$,$0.910$]} & $0.527$ \\
LLaVA-OV-Qwen2-7B & $0.910$ & $0.967$ & $22$ & $5$ & $0.815$ {\normalsize[$0.633$,$0.918$]} & $0.773$ \\
LLaVA-OV-1.5-4B & $0.927$ & $0.957$ & $13$ & $4$ & $0.591$ {\normalsize[$0.387$,$0.767$]} & $0.780$ \\
LLaVA-OV-1.5-8B & $0.940$ & $0.957$ & $11$ & $6$ & $0.611$ {\normalsize[$0.386$,$0.797$]} & $0.863$ \\
Qwen2-VL-2B & $0.900$ & $0.973$ & $24$ & $2$ & $0.800$ {\normalsize[$0.627$,$0.905$]} & $0.720$ \\
Qwen2-VL-7B & $0.900$ & $0.980$ & $26$ & $2$ & $0.867$ {\normalsize[$0.703$,$0.947$]} & $0.800$ \\
Qwen2.5-VL-3B & $0.917$ & $0.967$ & $18$ & $3$ & $0.720$ {\normalsize[$0.524$,$0.857$]} & $0.897$ \\
Qwen2.5-VL-7B & $0.877$ & $0.963$ & $29$ & $3$ & $0.784$ {\normalsize[$0.628$,$0.886$]} & $0.870$ \\
InternVL3-1B & $0.880$ & $0.963$ & $29$ & $4$ & $0.806$ {\normalsize[$0.650$,$0.902$]} & $0.790$ \\
InternVL3-8B & $0.947$ & $0.963$ & $8$ & $3$ & $0.500$ {\normalsize[$0.280$,$0.720$]} & $0.783$ \\
InternVL3-14B & $0.960$ & $0.970$ & $6$ & $3$ & $0.500$ {\normalsize[$0.254$,$0.746$]} & $0.887$ \\
\bottomrule
\end{tabular}
\end{suppwidth}
\end{table}

Option-label selection corrects many answer-text errors, although it can
also introduce new errors. Accordingly, Table~\ref{tab:app-cic-output-form} reports
both directions and Wilson intervals for the recovery proportions.
This control complements the factorial experiment, where candidate
order is held fixed across output formats.

\FloatBarrier
\clearpage
\subsection{Applying an MMBench cutoff to other tasks}
\label{app:pruning-diagnostic}

If visual dependency depth depends on the GAS, a layer chosen
on one benchmark may not preserve accuracy on another. To test this implication, we use the
MMBench-selected cutoff to zero visual states from layer 19 on
LLaVA-OV-1.5-8B and layer 15 on Qwen2.5-VL-7B. Table~\ref{tab:pruning-diagnostic}
reports accuracy divided by the clean baseline and includes FastV with
a 50\% visual token budget for reference.

\begin{table}[H]
\centering
\normalsize
\setlength{\tabcolsep}{4pt}
\caption{\textbf{Accuracy under an MMBench-selected cutoff.} Visual states are zeroed from layer 19 on LLaVA-OV-1.5-8B and layer 15 on Qwen2.5-VL-7B. Values are fractions of clean accuracy. FastV retains 50\% of visual tokens and is included as an accuracy reference.}
\label{tab:pruning-diagnostic}
\begin{suppwidth}
\begin{tabular}{llcc}
\toprule
Task & Model & MMBench cutoff & FastV, $50\%$ budget \\
\midrule
MMBench  & Qwen2.5-VL-7B    & $1.01$ & $0.99$ \\
POPE     & Qwen2.5-VL-7B    & $0.99$ & $0.99$ \\
GQA      & Qwen2.5-VL-7B    & $0.96$ & $0.98$ \\
\midrule
TextVQA  & Qwen2.5-VL-7B    & $0.14$ & $0.86$ \\
TextVQA  & LLaVA-OV-1.5-8B  & $0.71$ & $1.00$ \\
DocVQA   & Qwen2.5-VL-7B    & $0.06$ & $0.92$ \\
DocVQA   & LLaVA-OV-1.5-8B  & $0.77$ & $0.97$ \\
\bottomrule
\end{tabular}
\end{suppwidth}
\end{table}

The cutoff retains less accuracy on TextVQA and DocVQA than on the
fixed-choice settings. Moreover, the loss varies across models: retained
accuracy on TextVQA is 0.71 for LLaVA-OV-1.5-8B and 0.14 for
Qwen2.5-VL-7B; the DocVQA values are 0.77 and 0.06. Consistent with this pattern, the cutoff lies
before the open-ended dependency depth $\ell_{\mathrm{open}}$ in each case. Thus, a cutoff's
performance depends on both the task and model, motivating evaluation
under the intended answering setting. This diagnostic measures accuracy
under removal; it does not measure runtime.

\FloatBarrier
\section{Reproducibility and interpretation}
\label{app:reproducibility}

\paragraph{Evaluation settings.}
Each intervention gain uses the clean baseline from the same experiment.
Different sample sets and prompts can produce different clean accuracies.
The 300-example TextVQA/GQA comparison of answer requirements, 300-example candidate
experiment, and 1,000-example extended recovery evaluation therefore use
separate evaluation settings.

\paragraph{Layer indices and missing values.}
Removal, Transfer, and Freeze act at decoder-layer inputs. By contrast, probe
features are layer outputs, with actual indices in
Table~\ref{tab:linear-probe-full}. The figures and tables mark low clean baselines as LB and
unreported conditions as ---.

\paragraph{Uncertainty and data access.}
Bootstrap units follow the comparison: paired examples for replacement
and stable-depth analyses, model-task pairs for the stated cross-pair
Transfer and Freeze intervals, and whole tasks for the entropy robustness
check. Candidate selection intervals resample examples within each task while
keeping the three target models' predictions for each example together. The accompanying numerical
data and scripts reproduce the appendix figures and regression checks
without model checkpoints. Full model evaluations additionally require
the benchmark images and checkpoints.

\paragraph{Interpretation.}
The controlled comparisons establish that the GAS affects visual
dependency depth. Crucially, Transfer shows that intermediate visual states
contribute to open-ended answers under the original prompt, while Freeze
demonstrates the benefit of continued access without further state updates.
Together, these interventions support the Answer Bottleneck in the tested
decoder-only models on short answer, single-image tasks. The diagnostic with a supplied correct candidate
then quantifies the opportunity for error recovery, and
model-generated candidates improve accuracy without ground-truth access
during candidate construction or selection. Finally, comparisons on identical candidate pools show that the selection
procedure affects accuracy even when the candidate answers are unchanged.

\end{document}